\documentclass{article}

\usepackage{microtype}
\usepackage{graphicx}
\usepackage{subcaption}
\usepackage{booktabs} 

\usepackage{hyperref}

\usepackage[preprint]{icml2027}

\usepackage{amsmath,amsfonts,bm}

\def\eqref#1{equation~\ref{#1}}

\def\1{\bm{1}}

\DeclareMathAlphabet{\mathsfit}{\encodingdefault}{\sfdefault}{m}{sl}
\SetMathAlphabet{\mathsfit}{bold}{\encodingdefault}{\sfdefault}{bx}{n}

\usepackage{amssymb}
\usepackage{mathtools}
\usepackage{amsthm}

\usepackage[capitalize,noabbrev]{cleveref}

\icmltitlerunning{Scaling Laws for Speech-only Language Models}

\begin{document}

\twocolumn[
  \icmltitle{Scaling Laws for Speech-Only Language Models}

  \icmlsetsymbol{intern}{*}
  \icmlsetsymbol{ex}{**}
  \icmlsetsymbol{supervising}{$\dagger$}

  \begin{icmlauthorlist}
    \icmlauthor{Adel Moumen}{cam,intern}
    \icmlauthor{Eeshan Gunesh Dhekane}{apple}
    \icmlauthor{Dan Busbridge}{apple}
    \icmlauthor{Tatiana Likhomanenko}{apple,ex}\\
    \icmlauthor{Zakaria Aldeneh}{apple,supervising}
    \icmlauthor{Jie Chi}{apple,supervising}
    \icmlauthor{Maureen de Seyssel}{apple,supervising}
  \end{icmlauthorlist}

  \icmlaffiliation{cam}{Department of Engineering, University of Cambridge, Cambridge, UK}
  \icmlaffiliation{apple}{Apple}

  \icmlcorrespondingauthor{Adel Moumen}{am3303@cam.ac.uk}
  \icmlcorrespondingauthor{Maureen de Seyssel}{mdeseyssel@apple.com}

  \icmlkeywords{Scaling Laws, Spoken Language Models, Speech Tokenisation, ICML}

  \vskip 0.3in
]

\printAffiliationsAndNotice{\textsuperscript{*}Work done while interning at Apple. \textsuperscript{**}Work done while working at Apple. \textsuperscript{$\dagger$}Equal supervision. }

\begin{abstract}
Recent unified speech tokenisers are designed to capture \emph{paralinguistic} and \emph{acoustic} cues alongside linguistic content, allowing speech-only language models (\emph{spoken LMs}) to model not only what is said but also how it is spoken, without text supervision. Yet when one next-token objective must jointly model multiple scales of abstraction, from local acoustics to global linguistic structure, it remains unclear how spoken LMs scale with compute $C$ or compare with text LMs. Following an IsoFLOP approach across over $50$ model configurations trained from scratch on speech drawn from a $7$M-hour corpus, we first show that validation loss is a reliable proxy for core linguistic, vocal, and acoustic properties. Building on this link, we derive neural scaling laws describing how loss improves with capacity $N$ and data $D$, revealing a capacity-hungry regime ($N^* \propto C^{0.70}$ vs.\ $D^* \propto C^{0.34}$) that makes spoken LMs increasingly data-efficient at scale compared to text LMs. We validate extrapolation by training compute-optimal spoken LMs up to $7$B parameters, predicting loss within $0.25\%$ error and matching or surpassing text-initialised spoken LMs. Finally, comparing against text LMs trained on transcripts of the same corpus, we show that spoken and text LMs follow distinct scaling trajectories, with spoken LMs requiring orders of magnitude more compute to reach comparable linguistic accuracy.
\end{abstract}

\section{Introduction}
\label{sec:intro}

Speech is a natural and primary mode of human communication. Beyond \emph{linguistic} content (what is said), a spoken utterance carries \emph{paralinguistic} cues (how it is said), \emph{indexical} traits (who says it), and \emph{acoustic} information about the surrounding environment. Speech-based applications must capture these dimensions jointly: a voice assistant that ignores intonation or hesitation can misread a user's intent~\citep{lin-etal-2024-advancing}, while a podcast continuation that drifts in speaker identity, prosody, or room acoustics sounds unnatural even when its words make sense. Applying the autoregressive language model (LM) recipe directly to raw audio, speech-only LMs (hereafter \emph{spoken LMs}) aim to learn this rich signal without text supervision~\citep{lakhotia2021generative}. Early spoken LMs relied either on discrete units that capture mostly phonetic content, discarding paralinguistic, indexical, and acoustic detail~\citep{kharitonov2022text,choi2024self}, or on multi-stage pipelines that model phonetic and acoustic tokens separately~\citep{borsos2023audiolm}. More recently, unified speech tokenisers such as SpeechTokenizer~\citep{zhang2024speechtokenizer} and Mimi~\citep{defossez2024moshi} resolve this bottleneck by encoding both phonetic content and acoustic detail into discrete tokens, enabling a single autoregressive spoken LM to model both \emph{what} is said and \emph{how} it is spoken~\citep{defossez2024moshi}.

While unified tokenisers allow a single spoken LM to capture the full speech signal, turning this paradigm into capable models requires understanding how it scales. In text LMs, validation loss follows power laws in parameters and training tokens~\citep{kaplan2020scaling,hoffmann2022training} and correlates strongly with downstream performance~\citep{du2024understanding,gadre2025language}. These scaling laws imply systematic capability gains with compute and determine the compute-optimal allocation between model capacity and data. If spoken LMs obey analogous laws, all dimensions of speech should improve predictably with compute. Whether they do, however, is far from clear, as a single next-token objective must jointly model multiple scales of abstraction, from local acoustics and speaker identity to prosody and long-range linguistic structure. Although first attempts have been made to explore scaling laws for spoken input, \citet{cuervo2024scaling} study only phonetically oriented units and compare against text LMs from a different corpus, confounding modality with data. Meanwhile, studies that retain acoustic detail either use a non-traditional speech--text setup whose models underperform standard spoken LMs~\citep{manakul2026scaling}, or apply continuous diffusion over low-level mel-spectrograms, yielding models that fall short of the linguistic competence spoken LMs can achieve~\citep{ramapuram2026scaling}.

In this work, we study how spoken LMs scale when trained from scratch on unified tokens. Because unified tokens encode both phonetic content and acoustic detail, lower validation loss cannot simply be assumed to improve every aspect of speech: a model could reduce loss through finer acoustic prediction alone without improving linguistic, paralinguistic, or indexical coherence. Our study therefore unfolds in three stages, asking (i)~whether validation loss reliably tracks linguistic, paralinguistic, indexical, and acoustic performance; (ii)~whether it follows a predictive scaling law that governs compute-optimal parameter and token allocation; and (iii)~how spoken and text LMs compare in linguistic scaling when trained on the same corpus.

To answer these questions, we establish the first neural scaling laws for spoken LMs over unified tokens. We instantiate this setup with Mimi~\citep{defossez2024moshi}, a widely adopted unified speech tokeniser with strong semantic--acoustic preservation~\citep{mousavi2025discrete}, on speech drawn from a $7$M-hour English conversational corpus. Following the IsoFLOP methodology~\citep{hoffmann2022training}, we sweep roughly $50$ parameter-and-token configurations ($40$M to $3$B parameters) across eight compute budgets up to $3\times 10^{20}$~FLOPs, running three seeds per configuration (over $150$ runs in total). To ensure consistent optimisation without per-scale re-tuning, we transfer hyperparameters zero-shot via $\mu$P and CompleteP~\citep{yang2021tuning,dey2026don}. Our contributions follow this progression:
\begin{itemize}
    \item \textbf{Validation loss is a reliable proxy for core speech properties.} Lower validation loss consistently improves phonotactics, lexicon, syntax, and commonsense reasoning, alongside speaker consistency, acoustic continuity, and perceptual audio quality. Where trends diverge, two distinct regimes emerge: local prosodic sensitivity and sentiment continuity peak early at strong levels, whereas multiple-choice factual and world-knowledge tasks, as well as aligning paralinguistic or acoustic cues with spoken meaning, barely improve, exposing limits of uncurated next-token prediction on speech alone.
    \item \textbf{Spoken LMs follow accurate, capacity-hungry neural scaling laws.} A parametric loss law predicts a held-out compute budget within $0.31\%$ mean relative error and reveals an asymmetric compute-optimal regime: unlike text LMs, which scale parameters and tokens at comparable rates~\citep{hoffmann2022training}, spoken LMs scale model capacity far faster than training tokens ($N^* \propto C^{0.70}$ vs.\ $D^* \propto C^{0.34}$).
    \item \textbf{Compute-optimal scaling extrapolates accurately up to $7$B parameters from scratch.} Achieved validation losses across $1$B--$7$B spoken LMs match our extrapolated predictions within $0.25\%$ mean relative error, and the resulting models match or surpass text-initialised spoken LMs across syntactic, commonsense reasoning, and acoustic benchmarks.
    \item \textbf{Spoken and text LMs follow distinct linguistic scaling patterns.} Controlling for corpus composition by training text LMs from scratch on transcripts of our conversational corpus reveals a persistent accuracy and compute-efficiency advantage for text on purely linguistic tasks. Rather than indicating a failure to scale, this divergence, alongside spoken LMs' capacity-heavy allocation, may reflect an inherent modality trade-off: text LMs dedicate all capacity to lexical content, whereas spoken LMs partition parameters and compute across multiple scales of abstraction.
\end{itemize}

\section{Preliminaries}
\label{sec:preliminaries}

Spoken LMs built on unified speech tokenisers comprise three components: a frozen speech tokeniser that maps raw audio to multi-codebook discrete tokens, a trainable autoregressive LM over those tokens, and a frozen waveform decoder that reconstructs audio~\citep{lakhotia2021generative,defossez2024moshi,mousavi2025discrete}.

\paragraph{Speech tokeniser.}
Given a speech waveform $\mathbf{x} \in \mathbb{R}^T$, a unified speech tokeniser encodes $\mathbf{x}$ at a downsampled frame rate $T' \ll T$ and applies residual vector quantisation (RVQ)~\citep{zeghidour2021soundstream} across $Q$ coarse-to-fine codebooks of vocabulary size $K$, yielding discrete tokens $\mathbf{s} = (\mathbf{s}_1, \dots, \mathbf{s}_{T'}) \in \{1, \dots, K\}^{T' \times Q}$ with $\mathbf{s}_t = (s_t^1, \dots, s_t^Q)$. Semantic distillation during tokeniser training guides the first codebook ($q=1$) to capture phonetic structure while residual codebooks ($q=2, \dots, Q$) encode vocal and acoustic detail~\citep{zhang2024speechtokenizer,defossez2024moshi}.

\paragraph{Spoken language model.}
A decoder-only transformer~\citep{vaswani2017attention} models $\mathbf{s}$ autoregressively. Rather than predicting all $Q$ tokens of frame $t$ independently in parallel, we use the delayed codebook pattern of \citet{copet2023simple}, shifting codebook $q$ by $q-1$ steps so that $s_t^q$ conditions on both past frames and coarser tokens $s_t^{<q}$ of the current frame while maintaining one transformer step per frame. At each step, embeddings of the previous step's tokens are summed at the input and $Q$ linear heads predict the next token of each stream. Letting $\ell_q$ denote the mean token-level cross-entropy on codebook $q$, the model minimises the weighted loss
\begin{equation}
  \mathcal{L} = \frac{1}{\sum_{q=1}^{Q} w_q} \sum_{q=1}^{Q} w_q \, \ell_q,
  \label{eq:lm_loss}
\end{equation}
where $w_q > 0$ sets the relative weight of codebook $q$, typically upweighting the first codebook ($w_1 > w_{q>1}$) to balance linguistic and acoustic learning~\citep{defossez2024moshi,mousavi2025discrete,sugiura2025llama}.

\paragraph{Waveform decoder.}
A pre-trained waveform decoder maps discrete tokens $\mathbf{s}$ back to a waveform $\hat{\mathbf{x}}$. Because linguistic, vocal, and acoustic properties are all encoded in $\mathbf{s}$, the spoken LM models them jointly while the frozen decoder serves solely to reconstruct the audio signal~\citep{zhang2024speechtokenizer,defossez2024moshi}.

\section{Experimental Setup}
\label{sec:setup}

We next detail our architecture and training recipe (Section~\ref{sec:models_and_training}), IsoFLOP protocol (Section~\ref{sec:isoflop_protocol}), and pre-training and evaluation datasets (Sections~\ref{sec:data}--\ref{sec:evaluation}).

\subsection{Models and Training}
\label{sec:models_and_training}

Because changing the tokeniser alters the target loss, we fix one representative tokeniser and transformer architecture across all runs to isolate the effect of scale.

\paragraph{Speech tokeniser.}
We use Mimi~\citep{defossez2024moshi} for its strong semantic--acoustic balance~\citep{mousavi2025discrete}, streaming design, and wide adoption across recent spoken and speech--text LMs~\citep{sugiura2025llama,roy2026personaplex,chou2025flowslmjointlearninglinguistic,cross_lingual_interleaving}. Mimi distils WavLM~\citep{chen2022wavlm} phonetic features into its first codebook ($q=1$) and encodes vocal and acoustic detail across $31$ residual codebooks ($K=2048$ entries each) at $12.5$~Hz. Following standard practice~\citep{defossez2024moshi,mousavi2025discrete,sugiura2025llama}, we retain the first $Q=8$ codebooks with $w_1 = 10$ and $w_{2,\dots,8} = 1$ (ablated in Appendix~\ref{app:weights}).

\paragraph{Model architecture.}
All spoken LMs are decoder-only transformers~\citep{vaswani2017attention} trained from scratch. Hidden dimension scales linearly with depth at a fixed aspect ratio $d = 64\,n_{\text{layer}}$, with a fixed head dimension of $128$ so width scales via the number of attention heads. Architectural details are provided in Appendix~\ref{app:architecture}.

\paragraph{Optimisation.}
Models are trained with AdamW~\citep{loshchilov2017decoupled} under a cosine learning-rate schedule with $1{,}000$ linear warmup steps decaying to zero, using $524{,}288$ tokens per gradient step without data repetition. Linear layers use FP8 precision and all remaining operations use FP32.

\paragraph{Hyperparameter transfer.}
Unlike prior scaling studies of spoken and speech--text LMs~\citep{cuervo2024scaling,manakul2026scaling}, which rely on fixed or heuristic learning-rate schedules under standard parameterisation, all runs inherit hyperparameters zero-shot from a single base proxy via $\mu$P~\citep{yang2021tuning} and CompleteP~\citep{dey2026don}. Preserving optimal learning rate, weight decay, and $\beta_2$ across both width and depth avoids scale-dependent tuning bias without per-model sweeps, yielding more reliable optima and scaling exponents. Sweeping a $40$M-parameter ($4$-layer) base proxy trained for $10$k steps (${\sim}5$B tokens; candidate grid in Appendix~\ref{app:architecture}), we transfer the selected configuration ($\eta_0 = 0.5$, $\lambda_0 = 6\times 10^{-3}$, $\beta_2 = 0.95$) unchanged across all scales.

\subsection{IsoFLOP Scaling Protocol}
\label{sec:isoflop_protocol}

Following \citet{hoffmann2022training}, we sweep roughly $50$ configurations of non-embedding parameters $N$ and training frame steps $D$ across eight budgets $C \in \{1.8\times 10^{18},\allowbreak 3\times 10^{18},\allowbreak 9\times 10^{18},\allowbreak 1.8\times 10^{19},\allowbreak 3\times 10^{19},\allowbreak 9\times 10^{19},\allowbreak 1.8\times 10^{20},\allowbreak 3\times 10^{20}\}$~FLOPs. Training three seeds ($\{1337, 1338, 1339\}$) per configuration yields over $150$ runs spanning $40$M--$3$B parameters, with compute-optimal data budgets of $3.5$B--$20.3$B tokens. Compute estimates include transformer-backbone,
output-projection, and causal-attention costs, as detailed
in Appendix~\ref{app:flops_calculation}.

\begin{table*}[!t]
\caption{Benchmark accuracy (\%, chance: $50\%$) for our spoken LMs trained from scratch versus text-initialised spoken LMs; speech--text LMs, which train with text supervision, are shown for reference. SALMon averages consistency and alignment sub-tasks. Among spoken LMs, the best score per column is in \textbf{bold} and the second-best is \underline{underlined}.}
\label{tab:models}
\vspace{2pt}
\centering
\small
\setlength{\tabcolsep}{5pt}
\begin{tabular}{lrrccccc}
\toprule
Model & $N$ & $D$ & \texttt{sBLiMP} & \texttt{sWUGGY} & \texttt{sSC} & \texttt{sTC} & SALMon \\
\midrule
\multicolumn{8}{l}{\emph{Speech--text LMs}} \\
Spirit LM Base~\citep{nguyen2024spirit} & 7B & $\sim$175B & 58.5 & 66.8 & 61.0 & 82.9 & 56.7 \\
Spirit LM Expressive~\citep{nguyen2024spirit} & 7B & $\sim$175B & 54.6 & 64.7 & 56.9 & 75.4 & 65.7 \\
\midrule\midrule
\multicolumn{8}{l}{\emph{Text-initialised spoken LMs}} \\
Llama-Mimi-8B~\citep{sugiura2025llama} & 8B & $\sim$26.2B & 58.0 & 67.7 & 50.7 & 67.6 & \textbf{73.4} \\
Flow-SLM-1B~\citep{chou2025flowslmjointlearninglinguistic} & 1B & $\sim$2B & 60.1 & \underline{69.9} & 51.1 & 68.2 & 67.8 \\
Flow-SLM-1B-Ext~\citep{chou2025flowslmjointlearninglinguistic} & 1B & $\sim$2.9B & 61.3 & \textbf{70.7} & 51.8 & \underline{70.9} & 67.2 \\
\midrule
\multicolumn{8}{l}{\emph{Spoken LMs trained from scratch (ours)}} \\
IsoFLOP Best ($C = 3\times 10^{20}$) & 1.61B & 28.1B & 60.9 & 67.3 & 54.9 & 70.0 & 70.4 \\
\textbf{Scaled optimal 1B} & 1.1B & 13B & 59.0 & 67.2 & 53.8 & 69.7 & 69.7 \\
\textbf{Scaled optimal 3B} & 3.2B & 23B & 61.5 & 67.6 & \textbf{55.4} & 69.5 & 69.9 \\
\textbf{Scaled optimal 5B} & 4.8B & 32.6B & \textbf{62.7} & 68.1 & \underline{55.0} & \underline{70.9} & 70.4 \\
\textbf{Scaled optimal 7B} & 7B & 36.4B & \underline{62.5} & 68.7 & 54.4 & \textbf{72.8} & \underline{71.7} \\
\bottomrule
\end{tabular}
\end{table*}

\subsection{Datasets}
\label{sec:data}

Models are pre-trained on data drawn from $7$M hours of English conversational speech from licensed and publicly accessible sources, whose transcripts also train our matched text LMs (Section~\ref{sec:text_vs_speech}). Validation loss and continuation prompts use the LibriHeavy \texttt{test-clean-large} split~\citep{kang2024libriheavy}; Appendix~\ref{app:validation_loss_others} confirms consistent scaling trends on \texttt{test-other-large} and held-out in-domain speech.

\subsection{Evaluations}
\label{sec:evaluation}

Spanning linguistic, paralinguistic, indexical, and acoustic properties, we combine contrastive likelihood tasks with open-ended continuations (full details in Appendix~\ref{app:evaluations}).

\paragraph{Linguistic properties.}
With likelihood tasks, we evaluate lexical and syntactic acceptability on \texttt{sWUGGY} and \texttt{sBLiMP}~\citep{nguyen2020zero}, commonsense story completion on spoken StoryCloze (\texttt{sSC}) and TopicCloze (\texttt{sTC})~\citep{hassid2023textually}, and four-way world-knowledge reasoning on spoken \texttt{ARC-Easy} and \texttt{HellaSwag}. We regenerate \texttt{sBLiMP}, \texttt{sSC}, and \texttt{sTC} (plus spoken \texttt{ARC-Easy} and \texttt{HellaSwag}) using the Kokoro \texttt{af\_heart} voice;\footnote{\url{https://huggingface.co/hexgrad/Kokoro-82M}. Resynthesising from text (with text-corrected \texttt{sBLiMP} prompts) avoids legacy TTS artefacts that confound acoustic-sensitive tokens; all Table~\ref{tab:models} baselines use identical stimuli.} to verify robustness across synthetic voices and TTS systems, we also test multi-speaker Qwen3-TTS~\citep{hu2026qwen3} variants (\texttt{MS-sSC}, \texttt{MS-sTC}, \texttt{MS-ARC-Easy}). On continuations, we measure phoneme Jensen--Shannon divergence (\texttt{pJSD})~\citep{ramapuram2026scaling}, Whisper-transcribed~\citep{radford2023robust} generative perplexity (\texttt{GenPPL})~\citep{lakhotia2021generative}, and Sentence-BERT (\texttt{SBERT}) transcript similarity against ground-truth continuations~\citep{reimers2019sentence}.

\paragraph{Paralinguistic and indexical properties.}
With likelihood tasks, we measure speaker and gender consistency (indexical) plus sentiment consistency and sentiment--content alignment (paralinguistic) on SALMon~\citep{maimon2025salmon}, alongside prosodic-boundary sensitivity on ProsAudit (protosyntax and lexical)~\citep{de2023prosaudit}. On continuations, we compute cosine similarity between prompt and continuation speaker embeddings from a speaker-verification WavLM encoder~\citep{chen2022wavlm}.

\paragraph{Acoustic properties.}
With likelihood tasks from SALMon~\citep{maimon2025salmon}, we evaluate room impulse response (\texttt{RIR}) and background consistency plus background--content alignment. On continuations, we measure Fr\'echet Audio Distance (\texttt{FAD})~\citep{kilgour2018fr}, Meta AudioBox Aesthetics~\citep{tjandra2025meta}, \texttt{DNSMOS}~\citep{reddy2021dnsmos,reddy2022dnsmos_p835}, and \texttt{NISQA}~\citep{mittag2021nisqa}.

\paragraph{Evaluation protocol.}
Likelihood tasks score candidates with the training weights $w_q$ (Equation~\ref{eq:lm_loss}; ablations in Appendices~\ref{app:evals_same_weight_coarse_acoustic}--\ref{app:evals_coarse_codebook_only}). Continuation metrics use $2{,}000$ LibriHeavy \texttt{test-clean-large} utterances from $3$-second prompts, sampling at temperatures $0.8$ ($q=1$) and $0.6$ ($q>1$) and scoring ground-truth continuations as a human reference.

\begin{figure*}[!t]
    \centering
    \includegraphics[width=0.83\textwidth]{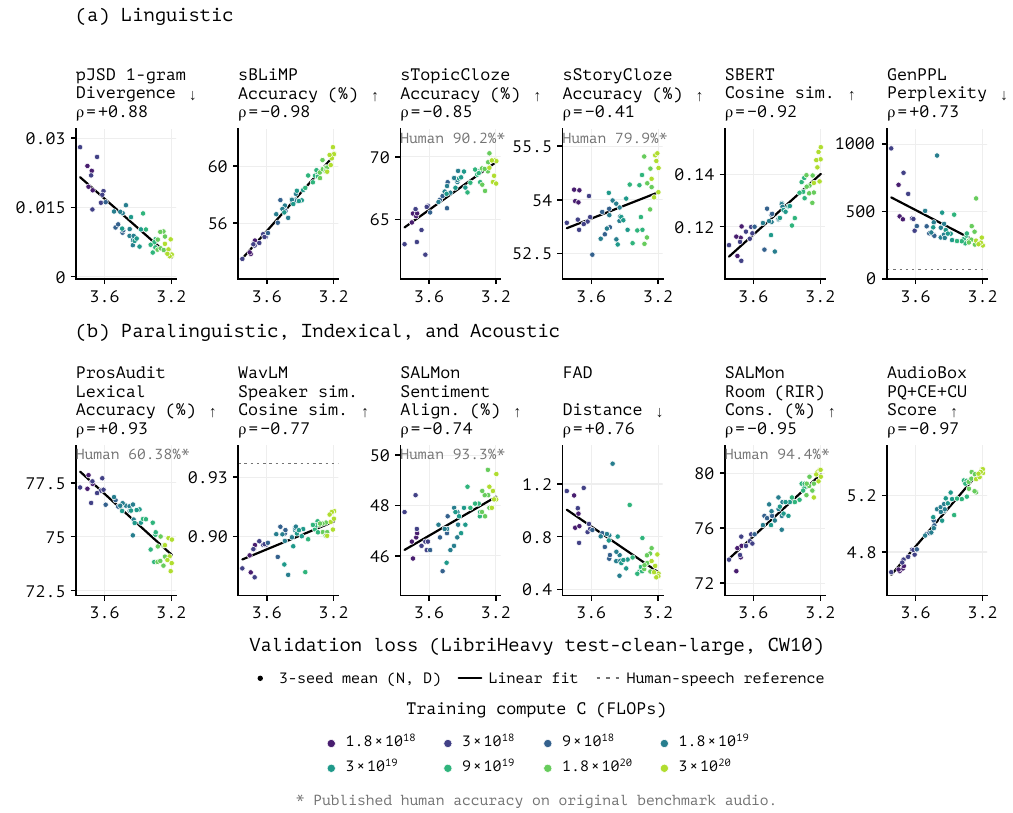}
    \caption{Evaluation metrics versus LibriHeavy \texttt{test-clean-large} validation loss across (a)~linguistic and (b)~paralinguistic, indexical, and acoustic metrics ($3$-seed means coloured by compute $C$). Annotated Spearman $\rho$ is computed against validation loss (negative $\rho$ on $\uparrow$ metrics and positive $\rho$ on $\downarrow$ metrics indicate gains as loss decreases). All $33$ metrics appear in Appendix~\ref{app:validation_loss_others} (Figure~\ref{fig:all_metrics_clean_cw10}).}
    \label{fig:benchmark-scaling}
\end{figure*}

\section{Results}
\label{sec:results}

We first verify that our baseline recipe is competitive (Section~\ref{sec:bench}), then test which speech properties track validation loss (Section~\ref{sec:loss_vs_speech}); fit and extrapolate compute-optimal scaling laws to $7$B parameters (Sections~\ref{sec:scaling_laws}--\ref{sec:scaling_up}); and compare linguistic scaling against corpus-matched text LMs (Section~\ref{sec:text_vs_speech}).

\subsection{Benchmarking our Setup}
\label{sec:bench}

Before fitting scaling laws, we check that our IsoFLOP recipe yields competitive spoken LMs. Comparing the lowest-loss sweep model ($C = 3\times 10^{20}$~FLOPs; $N = 1.61$B, $D = 28.1$B tokens) on our evaluation benchmarks in Table~\ref{tab:models} against text-initialised spoken LMs (Llama-Mimi-8B~\citep{sugiura2025llama} and Flow-SLM~\citep{chou2025flowslmjointlearninglinguistic}), with interleaved speech--text LMs (Spirit LM~\citep{nguyen2024spirit}) shown for reference, our cold-start model outperforms the much larger Llama-Mimi-8B on \texttt{sBLiMP} ($60.9\%$ vs.\ $58.0\%$), \texttt{sSC} ($54.9\%$ vs.\ $50.7\%$), and \texttt{sTC} ($70.0\%$ vs.\ $67.6\%$) while approaching its SALMon score ($70.4\%$ vs.\ $73.4\%$). Against Flow-SLM, it scores higher on \texttt{sSC} ($54.9\%$ vs.\ $51.1\text{--}51.8\%$) and SALMon ($70.4\%$ vs.\ $67.2\text{--}67.8\%$), matches closely on \texttt{sBLiMP} and \texttt{sTC}, and trails modestly on \texttt{sWUGGY} ($67.3\%$ vs.\ $69.9\text{--}70.7\%$). It also exceeds the Spirit LM references on \texttt{sBLiMP}, \texttt{sWUGGY}, and SALMon, trailing only on \texttt{sSC} and \texttt{sTC} where interleaved text confers a direct advantage, confirming a competitive baseline aligned with expected unified-token performance~\citep{mousavi2025discrete}.

\subsection{Validation Loss as a Predictor of Speech Properties}
\label{sec:loss_vs_speech}

Because our training loss (Equation~\ref{eq:lm_loss}) averages cross-entropy over the first and residual codebooks, lower validation loss could reflect finer local signal prediction without improving language or vocal coherence. Verifying that validation loss tracks our evaluation metrics across scales is therefore essential before using it as a scaling-law target~\citep{mousavi2025discrete,sugiura2025llama}. Figure~\ref{fig:benchmark-scaling} highlights $12$ representative metrics, with all $33$ reported in Appendix~\ref{app:validation_loss_others} (Figure~\ref{fig:all_metrics_clean_cw10}).

\paragraph{Linguistic properties.}
Figure~\ref{fig:benchmark-scaling}a shows monotonic gains with lower validation loss across phonotactics, lexicon, syntax, and story-level commonsense. Lexical (\texttt{sWUGGY}) and syntactic (\texttt{sBLiMP}) acceptability correlate tightly with loss ($|\rho| \in [0.93, 0.98]$; Figure~\ref{fig:all_metrics_clean_cw10}a), while commonsense story completion scales strongly on topical coherence (\texttt{sTC}, $\rho = -0.85$; \texttt{MS-sTC}, $\rho = -0.90$) and more gradually on causal endings (\texttt{sSC}, $53.0\% \to 55.3\%$, $\rho = -0.41$; \texttt{MS-sSC}, $\rho = -0.62$). Continuations mirror these gains: phoneme $1$- to $10$-gram divergences approach real speech (\texttt{pJSD}, $\rho \in [+0.88, +0.93]$), generative perplexity drops (\texttt{GenPPL}, $\rho = +0.73$), and reference semantic similarity rises (\texttt{SBERT}, $0.11 \to 0.15$, $\rho = -0.92$). By contrast, four-way multiple-choice world-knowledge benchmarks (\texttt{ARC-Easy}, \texttt{MS-ARC-Easy}, \texttt{HellaSwag}; Figure~\ref{fig:all_metrics_clean_cw10}a) remain flat near the $25\%$ chance floor, underscoring the difficulty of extracting factual knowledge from speech alone at these scales (Section~\ref{sec:text_vs_speech}).

\begin{figure*}[!t]
  \centering
  \includegraphics[width=0.8\textwidth]{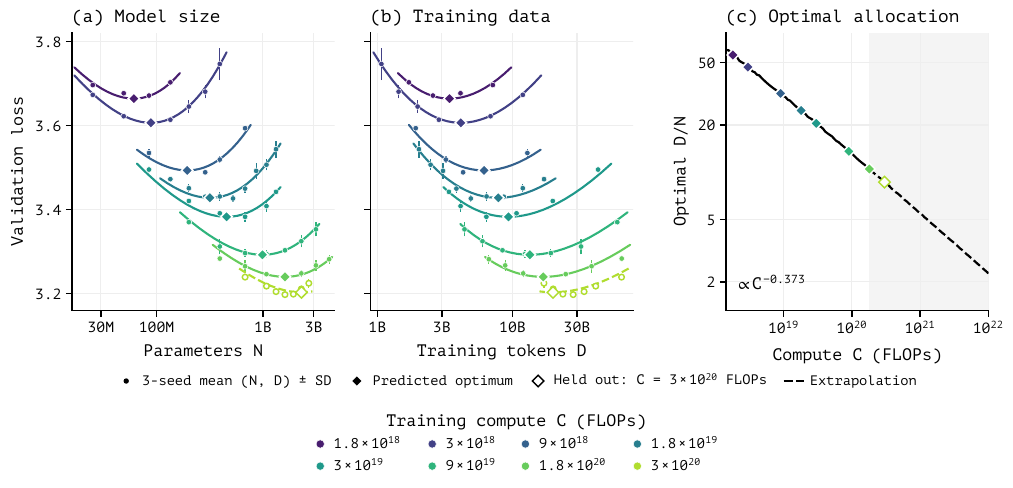}
  \caption{IsoFLOP analysis for spoken LMs. (a)~Validation loss versus non-embedding parameters $N$ and (b)~versus training tokens $D$ across eight compute budgets; stars mark compute-optimal minima. (c)~Optimal token-to-parameter ratio $(D/N)^*$ versus compute $C$, showing a steady shift toward larger model capacity as compute grows.}
  \label{fig:isoflop_cw10}
\end{figure*}

\paragraph{Paralinguistic and indexical properties.}
Indexical continuity scales cleanly: continuation WavLM speaker similarity approaches the $0.935$ ground-truth reference ($\rho = -0.77$; Figure~\ref{fig:benchmark-scaling}b), alongside strong gains in SALMon speaker and gender consistency ($\rho = -0.94$ each; Figure~\ref{fig:all_metrics_clean_cw10}c). Conversely, sensitivity to local prosodic breaks saturates at $1.8\times 10^{18}$~FLOPs, already exceeding the published human accuracy on ProsAudit lexical ($77.5\%$ vs.\ $60.4\%$; Figure~\ref{fig:benchmark-scaling}b) and nearing it on protosyntax (${\sim}78\text{--}79\%$ vs.\ $80.5\%$, $\rho = +0.43$). With lower loss, accuracy drifts slightly on ProsAudit lexical ($77.5\% \to 74.0\%$, $\rho = +0.93$, still $>13$~pp above published human accuracy) and SALMon sentiment consistency ($74\% \to 69\%$, $\rho = +0.88$). One possible explanation is that, because unified tokens expose the rich acoustic signal alongside prosody, stronger models may grow more sensitive to stimulus artefacts (spliced pauses in ProsAudit or synthetic transitions in SALMon) and attend to acoustic discontinuities rather than prosodic or affective cues alone.

\paragraph{Acoustic properties, perceptual quality, and semantic--acoustic alignment.}
Acoustic consistency and perceptual quality also scale strongly with lower loss (Figure~\ref{fig:benchmark-scaling}b): \texttt{FAD} drops toward the real-speech floor ($\rho = +0.76$), \texttt{DNSMOS} ($\rho = -0.68$) and \texttt{NISQA} ($\rho = -0.81$; Figure~\ref{fig:all_metrics_clean_cw10}e) rise steadily, AudioBox aesthetics ($\mathrm{PQ}+\mathrm{CE}+\mathrm{CU}$, $\rho = -0.97$) climb nearly linearly to match real speech ($|\rho| \ge 0.97$ per component), and SALMon \texttt{RIR} and in-domain background consistency improve cleanly ($|\rho| \in [0.90, 0.95]$; Figure~\ref{fig:all_metrics_clean_cw10}d). By contrast, SALMon sentiment--content ($46\% \to 49\%$, $\rho = -0.74$) and background--content (${\sim}53\text{--}54\%$, $\rho = +0.45$) alignment remain near $50\%$ chance. Because everyday conversations feature subtler affect than acted stimuli and rarely describe background sounds explicitly, uncurated next-token prediction provides limited cross-level grounding signal, which could require targeted post-training.

\paragraph{Summary across evaluated properties.}
Taken together, validation loss reliably predicts phonotactic, lexical, syntactic, and commonsense quality alongside speaker consistency, acoustic continuity, and perceptual quality, whereas weaker trends reflect early saturation (local prosodic breaks and sentiment continuity) or tasks requiring broad world knowledge or cross-level semantic--acoustic grounding. Moreover, rank correlations across all $33$ metrics vary by $\Delta|\rho| \le 0.01$ under uniform weights ($w_q = 1$; Appendix~\ref{app:evals_same_weight_coarse_acoustic}) or first-codebook loss ($q = 1$; Appendix~\ref{app:evals_coarse_codebook_only}), showing that first and residual codebooks improve in lockstep, with consistent trends across validation splits (Appendix~\ref{app:validation_loss_others}). Having validated loss as a meaningful target, we next model how it scales with compute, parameters, and data.  

\subsection{Fitting Neural Scaling Laws for Spoken LMs}
\label{sec:scaling_laws}

\begin{figure*}[!t]
  \centering
  \includegraphics[width=0.80\textwidth]{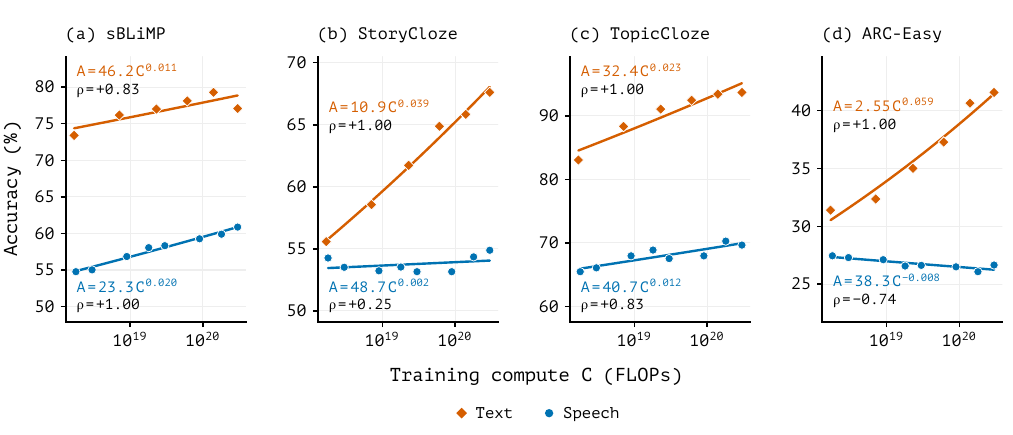}
  \caption{Linguistic accuracy versus compute $C$ for corpus-matched text LMs (diamonds) and compute-optimal spoken LMs (circles) on  (a)~\texttt{sBLiMP}, (b)~\texttt{sStoryCloze}, (c)~\texttt{sTopicCloze}, and (d)~length-normalised \texttt{ARC-Easy}, with fitted power laws $A$.}
  \label{fig:text_vs_speech}
\end{figure*}

Extending the additive power law $E + A/N^\alpha + B/D^\beta$ of \citet{hestness2017deep,kaplan2020scaling,hoffmann2022training}, we model validation loss with the coupled formulation of \citet{videau2026skaling}:
\begin{equation}
  \hat{L}(N, D) = \left(\frac{A}{N^{\alpha}} + \frac{B}{D^{\beta}}\right)^{k} + E,
  \label{eq:skaling}
\end{equation}
where $E$ is the irreducible entropy of tokenised speech, $A/N^\alpha$ and $B/D^\beta$ capture finite-capacity and finite-data error, and $k$ captures non-additive coupling. We fit $(\log A, \log B, \log E, \alpha, \beta, k)$ via L-BFGS-B on the Huber loss ($\delta = 10^{-3}$) of log-residuals (Appendix~\ref{app:neural_scaling_laws}).

\paragraph{Predictive accuracy on held-out compute.}
Holding out $C = 3\times 10^{20}$~FLOPs and fitting Equation~\ref{eq:skaling} on the seven budgets $C \le 1.8\times 10^{20}$~FLOPs yields clean U-shaped IsoFLOP curves across $N$ and $D$ (Figures~\ref{fig:isoflop_cw10}a--b) with $\alpha = 0.351$, $\beta = 0.792$, $k = 0.318$, and $E = 2.312$ (Table~\ref{tab:scaling_fit_app}). The fit attains $R^2 = 0.9972$ with $0.163\%$ train and $0.307\%$ held-out mean relative error (MRE), substantially tighter than the $0.49\%$ train and $0.80\%$ test MRE reported for continuous diffusion speech models~\citep{ramapuram2026scaling}.

\paragraph{Compute-optimal parameter and data allocation.}
Minimising $\hat{L}(N, D)$ per budget reveals a strongly asymmetric regime (Figure~\ref{fig:isoflop_cw10}c): $N^*(C) \propto C^{0.70}$ and $D^*(C) \propto C^{0.34}$, so $(D/N)^* \propto C^{-0.373}$ declines steadily with scale (each $10\times$ FLOP increase scales parameters by ${\sim}5.0\times$ vs.\ tokens by ${\sim}2.2\times$). Unlike text LMs~\citep{hoffmann2022training} and phonetically oriented spoken LMs~\citep{cuervo2024scaling}, which scale $N^*$ and $D^*$ nearly equally (${\sim}3.16\times$ per $10\times$ compute), unified-token spoken LMs are markedly capacity-hungry and increasingly sample-efficient at scale.

\subsection{Scaling Up Compute-Optimal Spoken LMs}
\label{sec:scaling_up}

Using the compute-optimal allocations derived in Section~\ref{sec:scaling_laws}, we train $1$B, $3$B, $5$B, and $7$B spoken LMs up to ${\sim}1.5\times 10^{21}$~FLOPs under the exact recipe of Section~\ref{sec:setup}. Achieved validation losses track our extrapolated frontier $L^*(C)$ across nearly an order of magnitude beyond the fitted grid, attaining a mean relative error of $0.251\%$ (Appendix~\ref{app:neural_scaling_laws}, Figure~\ref{fig:scaling_extrapolation_summary}b).

Benchmark results in Table~\ref{tab:models} (full breakdowns in Appendix~\ref{app:scaled_up_metrics}) confirm that scaling along this frontier yields systematic gains across linguistic and acoustic benchmarks. Moving from $1$B to $3$B--$7$B parameters improves \texttt{sBLiMP} ($59.0\% \to 62.7\%$), \texttt{sWUGGY} ($67.2\% \to 68.7\%$), \texttt{sSC} ($53.8\% \to 55.4\%$), \texttt{sTC} ($69.7\% \to 72.8\%$), and SALMon ($69.7\% \to 71.7\%$), alongside steady continuation gains in \texttt{SBERT}, \texttt{GenPPL}, \texttt{FAD}, and AudioBox (Appendix~\ref{app:scaled_up_metrics}, Figure~\ref{fig:scaleup_downstream}). Without text initialisation, our compute-optimal models achieve the strongest accuracies among spoken LMs on \texttt{sBLiMP} ($62.7\%$ vs.\ $61.3\%$ Flow-SLM-1B-Ext and $58.0\%$ Llama-Mimi-8B), \texttt{sSC} ($55.4\%$ vs.\ $51.8\%$ and $50.7\%$), and \texttt{sTC} ($72.8\%$ vs.\ $70.9\%$ and $67.6\%$), while surpassing Llama-Mimi-8B and approaching Flow-SLM on \texttt{sWUGGY} ($68.7\%$ vs.\ $67.7\%$ and $70.7\%$). Simultaneously, our $7$B model surpasses Flow-SLM by ${\sim}4$~pp on SALMon ($71.7\%$ vs.\ $67.2\text{--}67.8\%$) and approaches Llama-Mimi-8B ($73.4\%$),  while outperforming it by $3.7\text{--}5.2$~pp on syntax and commonsense. Our $5$B--$7$B spoken LMs also exceed the Spirit LM references on \texttt{sBLiMP}, \texttt{sWUGGY}, and SALMon, trailing only on \texttt{sSC} and \texttt{sTC}. Compute-optimal scaling from scratch thus combines strong syntactic and commonsense competence with expressive vocal and acoustic consistency.

\subsection{Comparing Spoken and Text Linguistic Scaling}
\label{sec:text_vs_speech}

Having shown that compute-optimal spoken LMs jointly scale \emph{what} is said and \emph{how} it is spoken, we ask how their linguistic scaling compares against text LMs, which model lexical content alone. Prior work compared audiobook- and TTS-trained spoken LMs against Pile-trained Pythia~\citep{cuervo2024scaling,pmlr-v202-biderman23a}, confounding modality with corpus composition. To control for training-corpus composition, we train six text LMs ($85$M--$1.61$B parameters) from scratch on transcripts of our conversational corpus with the same backbone and $\mu$P/CompleteP parameterisation, evaluating on written \texttt{sBLiMP}, \texttt{sSC}, \texttt{sTC}, and \texttt{ARC-Easy} (Appendix~\ref{app:text_scaling_setup}).

\paragraph{Accuracy gap beyond token density.}
Figure~\ref{fig:text_vs_speech} shows a large offset across all four tasks. On \texttt{sBLiMP}, \texttt{sSC}, and \texttt{sTC}, text LMs lead spoken LMs at matched compute by ${\sim}17.7$~pp on average (${\sim}20$, ${\sim}10$, and ${\sim}23$~pp), with our smallest text LM (${\sim}1.7\times 10^{18}$~FLOPs) already exceeding our $3\times 10^{20}$~FLOPs spoken LM. On \texttt{ARC-Easy} (Figure~\ref{fig:text_vs_speech}d), text LMs climb from $31.4\%$ to $41.6\%$ while spoken LMs stay near $25\%$ chance ($26\text{--}27\%$), showing that our corpus contains extractable factual signal that speech-only pre-training fails to surface at these scales. A natural hypothesis is that spoken LMs lag simply because speech uses ${\sim}3\times$ more tokens than text per word ($12.5$~Hz frames vs.\ ${\sim}4$ subword tokens/s). Yet our $3\times 10^{20}$~FLOPs spoken LM ($1.61$B parameters, $28.1$B frames) spans as many words as ${\sim}9$B text tokens and still trails our smallest text LM ($85$M parameters, $1.29$B tokens), which uses fewer parameters and far fewer words, indicating that factors beyond token rate drive this gap.

\paragraph{Relative scaling efficiency.}
Fitting power laws $M \propto C^{\gamma}$ across compute (Figure~\ref{fig:text_vs_speech}; Appendix~\ref{app:text_vs_speech_exponents}, Table~\ref{tab:gamma}), our conversational text LMs show a much flatter \texttt{sBLiMP} slope than Pile-trained Pythia ($0.011$ vs.\ $0.066$~\citep{cuervo2024scaling}) as transcripts already reach $73.5\%$ at $1.7\times 10^{18}$~FLOPs, underscoring the need for corpus-matched baselines. With $r = \gamma^{\text{text}} / \gamma^{\text{speech}}$, matching a $10\times$-compute text gain requires $10^r$ more compute for speech: ${\sim}83\times$ on \texttt{sTC} ($\gamma^{\text{speech}} = 0.012$ vs.\ $\gamma^{\text{text}} = 0.023$, $r \approx 1.92$), while spoken LMs scale far slower on \texttt{sSC} ($0.002$ vs.\ $0.039$) and remain flat on \texttt{ARC-Easy} ($-0.008$ vs.\ $0.059$). On \texttt{sBLiMP}, spoken LMs show a steeper relative slope ($0.020$ vs.\ $0.011$, $r = 0.55$) only because they start ${\sim}20$~pp lower, requiring ${\sim}10^4\times$ more compute beyond $3\times 10^{20}$~FLOPs to close the gap. Rather than a failure to scale, this divergence may reflect an inherent modality trade-off: text tokenisation strips vocal and acoustic variation upfront, whereas spoken LMs partition capacity across linguistic, prosodic, speaker, and acoustic structure, which could lower purely linguistic efficiency per FLOP and help explain their capacity-hungry regime ($N^* \propto C^{0.70}$).

\section{Related Work}
\label{sec:related_work}

\paragraph{Generative Spoken Language Modelling.}
Early spoken LMs such as GSLM~\citep{lakhotia2021generative} model discrete units clustered from self-supervised encoders~\citep{hsu2021hubert} with a separate unit vocoder~\citep{polyak2021speech}. Because these units mostly capture phonetic structure~\citep{choi2024self} and discard prosodic and speaker cues~\citep{kharitonov2022text}, the LM models lexical and syntactic content while leaving vocal and acoustic realisation to the vocoder; later works added prosody streams~\citep{kharitonov2022text}, dual-channel dialogue modelling~\citep{nguyen-etal-2023-generative}, or multi-stage phonetic-to-acoustic cascades~\citep{borsos2023audiolm,park2024long}.

Unified speech tokenisers such as SpeechTokenizer~\citep{zhang2024speechtokenizer} and Mimi~\citep{defossez2024moshi} collapse this hierarchy into one RVQ stream by distilling phonetic structure into the first codebook and vocal--acoustic detail into residual codebooks. With delayed patterns~\citep{copet2023simple} or flattening~\citep{sugiura2025llama}, one autoregressive LM predicts phonetic and acoustic tokens jointly (while Flow-SLM~\citep{chou2025flowslmjointlearninglinguistic} pairs discrete phonetic tokens with continuous flow matching), preserving vocal consistency alongside linguistic accuracy~\citep{mousavi2025discrete}. Whereas recent systems warm-start from text LMs~\citep{hassid2023textually,sugiura2025llama,chou2025flowslmjointlearninglinguistic} or interleave text~\citep{nguyen2024spirit,cuervo2026lfar}, we study spoken LMs trained from scratch on unified tokens.

\paragraph{Scaling Laws for Speech.}
Building on scaling frameworks in text LMs~\citep{kaplan2020scaling,hoffmann2022training} and acoustic encoders~\citep{droppo2021scaling}, several works report empirical gains across a few checkpoints of text-initialised or speech--text LMs without fitting parametric laws~\citep{hassid2023textually,maimon-etal-2025-slamming,maimon2025scaling}. Among parametric studies, \citet{cuervo2024scaling} model phonetically oriented HuBERT units, finding slower linguistic gains than Pile-trained Pythia~\citep{pmlr-v202-biderman23a}, but preclude prosodic, speaker, and acoustic evaluation while confounding modality with corpus differences. \citet{manakul2026scaling} run IsoFLOP sweeps under an interleaved Mimi--text objective where spoken syntax stays near chance, and \citet{ramapuram2026scaling} scale continuous log-mel diffusion with predictable loss and phonotactic scaling but limited higher-level linguistic accuracy. We instead derive compute-optimal scaling laws for spoken LMs trained from scratch on unified tokens, the prevailing paradigm for single-stage spoken LMs, linking loss across speech and acoustic properties, extrapolating to $7$B parameters, and comparing against corpus-matched text LMs.

\section{Conclusion}
\label{sec:conclusion}

We studied how speech-only LMs (\emph{spoken LMs}) scale when trained from scratch on unified tokens that jointly encode linguistic content, paralinguistic, indexical, and acoustics. Validation loss reliably tracks core phonotactic, lexical, syntactic, commonsense, speaker, and acoustic quality, while separating early-saturating prosodic sensitivity from multiple-choice world-knowledge tasks and semantic--acoustic alignment, which barely improve under uncurated pre-training. Building on this link, we derived accurate parametric scaling laws revealing a strongly capacity-hungry compute-optimal regime ($N^* \propto C^{0.70}$ vs.\ $D^* \propto C^{0.34}$) and validated them up to $7$B parameters ($0.25\%$ loss error), matching or surpassing text-initialised spoken LMs without text supervision. Controlling for corpus composition via transcript-matched text LMs nevertheless shows that spoken and text LMs follow distinct linguistic scaling patterns: spoken LMs require orders of magnitude more compute to reach comparable linguistic accuracy, reflecting the potential cost of partitioning capacity across the diverse information encoded in speech.

\paragraph{Limitations.}
Our study examines speech-only LMs trained from scratch with Mimi under a fixed architecture and recipe on English conversational speech; generalisation to other tokenisers, architectures, languages, and data distributions remains to be established. Moreover, although transcript matching controls for corpus composition in our text--speech comparison, differences in token granularity, effective linguistic context, and speech variability persist; the observed efficiency gap thus characterises our setup, while attributing it to an inherent modality trade-off remains a hypothesis. Finally, our evaluation relies on automatic metrics, leaving human-perceived quality to future work.

\section*{Research Scope and Production Relevance}
This work is conducted exclusively for research purposes, with the goal of understanding the scaling behaviour of speech-only LMs. None of the models, training methodologies, architectural configurations, or experimental approaches investigated in this study have been used in production or incorporated into any deployed products or services. The experiments and findings presented here are exploratory and should not be interpreted as reflecting the architecture, capabilities, design decisions, or future plans of any production system.

\section*{Impact Statement}

This work advances our understanding of how speech-only language models scale with model capacity, training data, and compute.
By providing empirical scaling laws, our findings may help researchers allocate computational resources more efficiently and reduce the need for costly exploratory training runs. Advances in spoken language modelling may benefit applications such as assistive communication for low-resource languages and spoken conversational systems.

Our results show improvements in speaker consistency and acoustic quality as models scale. These improvements could facilitate misuse, including voice impersonation and misleading audio recordings. However, improved audio quality does not guarantee accurate or coherent content. Natural-sounding outputs may therefore encourage users to place more trust in these models than their linguistic and factual capabilities warrant.

Importantly, our study focuses exclusively on pre-training and does not investigate conversational post-training or full-duplex interactions with human users. Such settings may alter both the capabilities of spoken LMs and the risks associated with their use. Understanding how these scaling trends translate to interactive systems, and how users perceive
and respond to increasingly realistic synthetic speech, remains an important direction for future research.

\section*{AI Disclosure Statement}

Generative AI tools were used to assist drafting and revising portions of the manuscript, and improving the clarity and presentation of our work as well as assisting in writing code. The authors reviewed the AI assisted text and take full responsibility for the content of this manuscript and the validity of the reported findings.

\bibliography{main}

@string{icassp = "Proc. ICASSP"}

@string{interspeech = "Proc. Interspeech"}

@string{neurips = "Proc. NeurIPS"}

@string{emnlp = "Proc. EMNLP"}

@string{iclr = "Proc. ICLR"}

@string{icml = "Proc. ICML"}

@string{asru = "Proc. ASRU"}

@string{acl = "Proc. ACL"}

@string{colm = "Proc. COLM"}

@article{lakhotia2021generative,
    title = "On Generative Spoken Language Modeling from Raw Audio",
    author = "Lakhotia, Kushal  and
      Kharitonov, Eugene  and
      Hsu, Wei-Ning  and
      Adi, Yossi  and
      Polyak, Adam  and
      Bolte, Benjamin  and
      Nguyen, Tu-Anh  and
      Copet, Jade  and
      Baevski, Alexei  and
      Mohamed, Abdelrahman  and
      Dupoux, Emmanuel",
    journal = "Transactions of the Association for Computational Linguistics",
    volume = "9",
    year = "2021",
    pages = "1336--1354",
}

@inproceedings{kharitonov2022text,
    title = "Text-Free Prosody-Aware Generative Spoken Language Modeling",
    author = "Kharitonov, Eugene  and
      Lee, Ann  and
      Polyak, Adam  and
      Adi, Yossi  and
      Copet, Jade  and
      Lakhotia, Kushal  and
      Nguyen, Tu Anh  and
      Riviere, Morgane  and
      Mohamed, Abdelrahman  and
      Dupoux, Emmanuel  and
      Hsu, Wei-Ning",
    booktitle = acl,
    month = may,
    year = "2022",
    pages = "8666--8681",
}

@ARTICLE{hsu2021hubert,
  author={Hsu, Wei-Ning and Bolte, Benjamin and Tsai, Yao-Hung Hubert and Lakhotia, Kushal and Salakhutdinov, Ruslan and Mohamed, Abdelrahman},
  journal={IEEE/ACM Transactions on Audio, Speech, and Language Processing}, 
  title={HuBERT: Self-Supervised Speech Representation Learning by Masked Prediction of Hidden Units}, 
  year={2021},
  volume={29},
  number={},
  pages={3451-3460},
  }

@article{borsos2023audiolm,
author = {Borsos, Zal{\'a}n and Marinier, Rapha{\"e}l and Vincent, Damien and Kharitonov, Eugene and Pietquin, Olivier and Sharifi, Matt and Roblek, Dominik and Teboul, Olivier and Grangier, David and Tagliasacchi, Marco and Zeghidour, Neil},
title = {AudioLM: A Language Modeling Approach to Audio Generation},
year = {2023},
issue_date = {2023},
volume = {31},
issn = {2329-9290},
journal = {IEEE/ACM Transactions on Audio, Speech, and Language Processing},
month = jun,
pages = {2523–2533},
numpages = {11}
}

@article{zeghidour2021soundstream,
author = {Zeghidour, Neil and Luebs, Alejandro and Omran, Ahmed and Skoglund, Jan and Tagliasacchi, Marco},
title = {SoundStream: An End-to-End Neural Audio Codec},
year = {2021},
issue_date = {2022},
volume = {30},
issn = {2329-9290},
journal = {IEEE/ACM Transactions on Audio, Speech, and Language Processing},
month = nov,
pages = {495–507},
numpages = {13}
}

@inproceedings{
zhang2024speechtokenizer,
title={SpeechTokenizer: Unified Speech Tokenizer for Speech Language Models},
author={Xin Zhang and Dong Zhang and Shimin Li and Yaqian Zhou and Xipeng Qiu},
booktitle=iclr,
year={2024},
}

@article{defossez2024moshi,
  title={Moshi: a speech-text foundation model for real-time dialogue},
  author={D{\'e}fossez, Alexandre and Mazar{\'e}, Laurent and Orsini, Manu and Royer, Am{\'e}lie and P{\'e}rez, Patrick and J{\'e}gou, Herv{\'e} and Grave, Edouard and Zeghidour, Neil},
  journal={arXiv preprint arXiv:2410.00037},
  year={2024}
}

@article{sugiura2025llama,
  title={Llama-Mimi: Exploring the Limits of Flattened Speech Language Modeling},
  author={Sugiura, Issa and Kurita, Shuhei and Oda, Yusuke and Higashinaka, Ryuichiro},
  journal={arXiv preprint arXiv:2509.14882},
  year={2025}
}

@article{
mousavi2025discrete,
title={Discrete Audio Tokens: More Than a Survey!},
author={Pooneh Mousavi and Gallil Maimon and Adel Moumen and Darius Petermann and Jiatong Shi and Haibin Wu and Haici Yang and Anastasia Kuznetsova and Artem Ploujnikov and Ricard Marxer and Bhuvana Ramabhadran and Benjamin Elizalde and Loren Lugosch and Jinyu Li and Cem Subakan and Phil Woodland and Minje Kim and Hung-yi Lee and Shinji Watanabe and Yossi Adi and Mirco Ravanelli},
journal={Transactions on Machine Learning Research},
issn={2835-8856},
year={2025},
note={}
}

@article{manakul2026scaling,
  title={Scaling Open Discrete Audio Foundation Models with Interleaved Semantic, Acoustic, and Text Tokens},
  author={Manakul, Potsawee and Gan, Woody Haosheng and Bartelds, Martijn and Sun, Guangzhi and Held, William and Yang, Diyi},
  journal={arXiv preprint arXiv:2602.16687},
  year={2026}
}

@inproceedings{roy2026personaplex,
  title={Personaplex: Voice and role control for full duplex conversational speech models},
  author={Roy, Rajarshi and Raiman, Jonathan and Lee, Sang-gil and Ene, Teodor-Dumitru and Kirby, Robert and Kim, Sungwon and Kim, Jaehyeon and Catanzaro, Bryan},
  booktitle=icassp,
  pages={16137--16141},
  year={2026},
}

@inproceedings{cuervo2024scaling,
  title={Scaling properties of speech language models},
  author={Cuervo, Santiago and Marxer, Ricard},
  booktitle=emnlp,
  pages={351--361},
  year={2024}
}

@inproceedings{choi2024self,
  title     = {{Self-Supervised Speech Representations are More Phonetic than Semantic}},
  author    = {Kwanghee Choi and Ankita Pasad and Tomohiko Nakamura and Satoru Fukayama and Karen Livescu and Shinji Watanabe},
  year      = {2024},
  booktitle = interspeech,
  pages     = {4578--4582},
  issn      = {2958-1796},
}

@article{kaplan2020scaling,
  title={Scaling laws for neural language models},
  author={Kaplan, Jared and McCandlish, Sam and Henighan, Tom and Brown, Tom B and Chess, Benjamin and Child, Rewon and Gray, Scott and Radford, Alec and Wu, Jeffrey and Amodei, Dario},
  journal={arXiv preprint arXiv:2001.08361},
  year={2020}
}

@inproceedings{hoffmann2022training,
 author = {Hoffmann, Jordan and Borgeaud, Sebastian and Mensch, Arthur and Buchatskaya, Elena and Cai, Trevor and Rutherford, Eliza and de Las Casas, Diego and Hendricks, Lisa Anne and Welbl, Johannes and Clark, Aidan and Hennigan, Thomas and Noland, Eric and Millican, Katherine and van den Driessche, George and Damoc, Bogdan and Guy, Aurelia and Osindero, Simon and Simonyan, Kar\'{e}n and Elsen, Erich and Vinyals, Oriol and Rae, Jack and Sifre, Laurent},
 booktitle = neurips,
 pages = {30016--30030},
 title = {An empirical analysis of compute-optimal large language model training},
 volume = {35},
 year = {2022}
}

@INPROCEEDINGS{cross_lingual_interleaving,
  author={Moumen, Adel and Sun, Guangzhi and Woodland, Philip C.},
  booktitle=icassp, 
  title={Cross-Lingual Interleaving for Speech Language Models}, 
  year={2026},
  volume={},
  number={},
  pages={17787-17791},
}

@inproceedings{hassid2023textually,
 author = {Hassid, Michael and Remez, Tal and Nguyen, Tu Anh and Gat, Itai and CONNEAU, Alexis and Kreuk, Felix and Copet, Jade and Defossez, Alexandre and Synnaeve, Gabriel and Dupoux, Emmanuel and Schwartz, Roy and Adi, Yossi},
 booktitle = neurips,
 pages = {63483--63501},
 title = {Textually Pretrained Speech Language Models},
 volume = {36},
 year = {2023}
}

@ARTICLE{chen2022wavlm,
  author={Chen, Sanyuan and Wang, Chengyi and Chen, Zhengyang and Wu, Yu and Liu, Shujie and Chen, Zhuo and Li, Jinyu and Kanda, Naoyuki and Yoshioka, Takuya and Xiao, Xiong and Wu, Jian and Zhou, Long and Ren, Shuo and Qian, Yanmin and Qian, Yao and Wu, Jian and Zeng, Michael and Yu, Xiangzhan and Wei, Furu},
  journal={IEEE Journal of Selected Topics in Signal Processing}, 
  title={WavLM: Large-Scale Self-Supervised Pre-Training for Full Stack Speech Processing}, 
  year={2022},
  volume={16},
  number={6},
  pages={1505-1518},
  }

@article{copet2023simple,
  title={Simple and controllable music generation},
  author={Copet, Jade and Kreuk, Felix and Gat, Itai and Remez, Tal and Kant, David and Synnaeve, Gabriel and Adi, Yossi and D{\'e}fossez, Alexandre},
  journal=neurips,
  volume={36},
  pages={47704--47720},
  year={2023}
}

@article{vaswani2017attention,
  title={Attention is all you need},
  author={Vaswani, Ashish and Shazeer, Noam and Parmar, Niki and Uszkoreit, Jakob and Jones, Llion and Gomez, Aidan N and Kaiser, {\L}ukasz and Polosukhin, Illia},
  journal=neurips,
  volume={30},
  year={2017}
}

@inproceedings{polyak2021speech,
  title     = {{Speech Resynthesis from Discrete Disentangled Self-Supervised Representations}},
  author    = {Adam Polyak and Yossi Adi and Jade Copet and Eugene Kharitonov and Kushal Lakhotia and Wei-Ning Hsu and Abdelrahman Mohamed and Emmanuel Dupoux},
  year      = {2021},
  booktitle = interspeech,
  pages     = {3615--3619},
  issn      = {2958-1796},
}

@article{hestness2017deep,
  title={Deep learning scaling is predictable, empirically},
  author={Hestness, Joel and Narang, Sharan and Ardalani, Newsha and Diamos, Gregory and Jun, Heewoo and Kianinejad, Hassan and Patwary, Md Mostofa Ali and Yang, Yang and Zhou, Yanqi},
  journal={arXiv preprint arXiv:1712.00409},
  year={2017}
}

@article{videau2026skaling,
  title={Skaling: Chinchilla's Exponents Meet Kaplan's Coupling},
  author={Videau, Mathurin and Youbi-Idrissi, Badr and Lopez-Paz, David and Ahuja, Kartik},
  journal={arXiv preprint arXiv:2608.07222},
  year={2026}
}

@inproceedings{ramapuram2026scaling,
  title     = {{Scaling Properties of Continuous Diffusion Spoken Language Models}},
  author    = {Jason Ramapuram and Eeshan Gunesh Dhekane and Amitis Shidani and Dan Busbridge and Bogdan Mazoure and Zijin Gu and Russ Webb and Tatiana Likhomanenko and Navdeep Jaitly},
  year      = {2026},
  booktitle = interspeech,
  pages     = {4042--4051},
  issn      = {2958-1796},
}

@article{yang2021tuning,
  title={Tuning large neural networks via zero-shot hyperparameter transfer},
  author={Yang, Ge and Hu, Edward and Babuschkin, Igor and Sidor, Szymon and Liu, Xiaodong and Farhi, David and Ryder, Nick and Pachocki, Jakub and Chen, Weizhu and Gao, Jianfeng},
  journal=neurips,
  volume={34},
  pages={17084--17097},
  year={2021}
}

@inproceedings{radford2023robust,
  title={Robust speech recognition via large-scale weak supervision},
  author={Radford, Alec and Kim, Jong Wook and Xu, Tao and Brockman, Greg and McLeavey, Christine and Sutskever, Ilya},
  booktitle=icml,
  pages={28492--28518},
  year={2023},
}

@inproceedings{
loshchilov2017decoupled,
title={Decoupled Weight Decay Regularization},
author={Ilya Loshchilov and Frank Hutter},
booktitle=iclr,
year={2019},
}

@article{nguyen2020zero,
  title={The zero resource speech benchmark 2021: Metrics and baselines for unsupervised spoken language modeling},
  author={Nguyen, Tu Anh and de Seyssel, Maureen and Roz{\'e}, Patricia and Rivi{\`e}re, Morgane and Kharitonov, Evgeny and Baevski, Alexei and Dunbar, Ewan and Dupoux, Emmanuel},
  journal={arXiv preprint arXiv:2011.11588},
  year={2020}
}

@inproceedings{maimon2025salmon,
  title={Salmon: A suite for acoustic language model evaluation},
  author={Maimon, Gallil and Roth, Amit and Adi, Yossi},
  booktitle=icassp,
  pages={1--5},
  year={2025},
}

@article{nguyen2024spirit,
    title = "{S}pi{R}it-{LM}: Interleaved Spoken and Written Language Model",
    author = "Nguyen, Tu Anh  and
      Muller, Benjamin  and
      Yu, Bokai  and
      Costa-jussa, Marta R.  and
      Elbayad, Maha  and
      Popuri, Sravya  and
      Ropers, Christophe  and
      Duquenne, Paul-Ambroise  and
      Algayres, Robin  and
      Mavlyutov, Ruslan  and
      Gat, Itai  and
      Williamson, Mary  and
      Synnaeve, Gabriel  and
      Pino, Juan  and
      Sagot, Beno{\^i}t  and
      Dupoux, Emmanuel",
    journal = "Transactions of the Association for Computational Linguistics",
    volume = "13",
    year = "2025",
    pages = "30--52",
}

@inproceedings{kang2024libriheavy,
  title={Libriheavy: A 50,000 hours ASR corpus with punctuation casing and context},
  author={Kang, Wei and Yang, Xiaoyu and Yao, Zengwei and Kuang, Fangjun and Yang, Yifan and Guo, Liyong and Lin, Long and Povey, Daniel},
  booktitle=icassp,
  pages={10991--10995},
  year={2024},
}

@article{dey2026don,
  title={Don't be lazy: CompleteP enables compute-efficient deep transformers},
  author={Dey, Nolan and Zhang, Bin and Noci, Lorenzo and Li, Mufan and Bordelon, Blake and Bergsma, Shane and Pehlevan, Cengiz and Hanin, Boris and Hestness, Joel},
  journal=neurips,
  volume={38},
  pages={137707--137739},
  year={2026}
}

@inproceedings{maimon-etal-2025-slamming,
    title = "Slamming: Training a Speech Language Model on One {GPU} in a Day",
    author = "Maimon, Gallil  and
      Elmakies, Avishai  and
      Adi, Yossi",
    booktitle = acl,
    month = jul,
    year = "2025",
    pages = "12201--12216",
}

@inproceedings{park2024long,
author = {Park, Se Jin and Salazar, Julian and Jansen, Aren and Kinoshita, Keisuke and Ro, Yong Man and Skerry-Ryan, RJ},
title = {Long-form speech generation with spoken language models},
year = {2025},
booktitle = icml,
articleno = {1928},
numpages = {17},
location = {Vancouver, Canada},
series = {ICML'25}
}

@inproceedings{
maimon2025scaling,
title={Scaling Analysis of Interleaved Speech-Text Language Models},
author={Gallil Maimon and Michael Hassid and Amit Roth and Yossi Adi},
booktitle=colm,
year={2025},
}

@inproceedings{
cuervo2026lfar,
title={{LF}{\texttwosuperior}{AR}: Accounting for Layerwise Dynamics to Improve Multimodal Adaptation of Language Models},
author={Santiago Cuervo and Adel Moumen and Yanis Labrak and Sameer Khurana and Antoine LAURENT and Mickael Rouvier and Phil Woodland and Ricard Marxer},
booktitle=colm,
year={2026},
}

@misc{hu2026qwen3,
      title={Qwen3-TTS Technical Report}, 
      author={Hangrui Hu and Xinfa Zhu and Ting He and Dake Guo and Bin Zhang and Xiong Wang and Zhifang Guo and Ziyue Jiang and Hongkun Hao and Zishan Guo and Xinyu Zhang and Pei Zhang and Baosong Yang and Jin Xu and Jingren Zhou and Junyang Lin},
      year={2026},
      eprint={2601.15621},
      archivePrefix={arXiv},
      primaryClass={cs.SD},
}

@inproceedings{de2023prosaudit,
  title     = {{ProsAudit, a prosodic benchmark for self-supervised speech models}},
  author    = {Maureen {de Seyssel} and Marvin Lavechin and Hadrien Titeux and Arthur Thomas and Gwendal Virlet and Andrea Santos Revilla and Guillaume Wisniewski and Bogdan Ludusan and Emmanuel Dupoux},
  year      = {2023},
  booktitle = interspeech,
  pages     = {2963--2967},
  issn      = {2958-1796},
}

@inproceedings{kilgour2018fr,
  title     = {{Fréchet Audio Distance: A Reference-Free Metric for Evaluating Music Enhancement Algorithms}},
  author    = {Kevin Kilgour and Mauricio Zuluaga and Dominik Roblek and Matthew Sharifi},
  year      = {2019},
  booktitle = interspeech,
  pages     = {2350--2354},
  issn      = {2958-1796},
}

@INPROCEEDINGS{tjandra2025meta,
  author={Tjandra, Andros and Wu, Yi-Chiao and Guo, Baishan and Hoffman, John and Ellis, Brian and Vyas, Apoorv and Shi, Bowen and Chen, Sanyuan and Le, Matt and Zacharov, Nick and Wood, Carleigh and Lee, Ann and Hsu, Wei-Ning},
  booktitle=asru, 
  title={Meta Audiobox Aesthetics: Unified Automatic Assessment for Speech, Music and Sound}, 
  year={2025},
  volume={},
  number={},
  pages={1-8},
}

@inproceedings{reddy2021dnsmos,
  title={DNSMOS: A non-intrusive perceptual objective speech quality metric to evaluate noise suppressors},
  author={Reddy, Chandan KA and Gopal, Vishak and Cutler, Ross},
  booktitle=icassp,
  pages={6493--6497},
  year={2021},
}

@inproceedings{reddy2022dnsmos_p835,
  title={DNSMOS P. 835: A non-intrusive perceptual objective speech quality metric to evaluate noise suppressors},
  author={Reddy, Chandan KA and Gopal, Vishak and Cutler, Ross},
  booktitle=icassp,
  pages={886--890},
  year={2022},
}

@inproceedings{mittag2021nisqa,
  title     = {{NISQA: A Deep CNN-Self-Attention Model for Multidimensional Speech Quality Prediction with Crowdsourced Datasets}},
  author    = {Gabriel Mittag and Babak Naderi and Assmaa Chehadi and Sebastian Möller},
  year      = {2021},
  booktitle = interspeech,
  pages     = {2127--2131},
  issn      = {2958-1796},
}

@misc{chou2025flowslmjointlearninglinguistic,
      title={Flow-SLM: Joint Learning of Linguistic and Acoustic Information for Spoken Language Modeling}, 
      author={Ju-Chieh Chou and Jiawei Zhou and Karen Livescu},
      year={2025},
      eprint={2508.09350},
      archivePrefix={arXiv},
      primaryClass={cs.CL},
}

@inproceedings{droppo2021scaling,
  author    = {Jasha Droppo and Oguz Elibol},
  title     = {Scaling Laws for Acoustic Models},
  booktitle = interspeech,
  pages     = {2576--2580},
  year      = {2021},
}

@article{nguyen-etal-2023-generative,
    title = "Generative Spoken Dialogue Language Modeling",
    author = "Nguyen, Tu Anh  and
      Kharitonov, Eugene  and
      Copet, Jade  and
      Adi, Yossi  and
      Hsu, Wei-Ning  and
      Elkahky, Ali  and
      Tomasello, Paden  and
      Algayres, Robin  and
      Sagot, Beno{\^i}t  and
      Mohamed, Abdelrahman  and
      Dupoux, Emmanuel",
    journal = "Transactions of the Association for Computational Linguistics",
    volume = "11",
    year = "2023",
    pages = "250--266",
}

@inproceedings{du2024understanding,
  title={Understanding Emergent Abilities of Language Models from the Loss Perspective},
  author={Du, Zhengxiao and Zeng, Aohan and Dong, Yuxiao and Tang, Jie},
  booktitle=neurips,
  volume={37},
  year={2024}
}

@inproceedings{
gadre2025language,
title={Language models scale reliably with over-training and on downstream tasks},
author={Samir Yitzhak Gadre and Georgios Smyrnis and Vaishaal Shankar and Suchin Gururangan and Mitchell Wortsman and Rulin Shao and Jean Mercat and Alex Fang and Jeffrey Li and Sedrick Keh and Rui Xin and Marianna Nezhurina and Igor Vasiljevic and Luca Soldaini and Jenia Jitsev and Alex Dimakis and Gabriel Ilharco and Pang Wei Koh and Shuran Song and Thomas Kollar and Yair Carmon and Achal Dave and Reinhard Heckel and Niklas Muennighoff and Ludwig Schmidt},
booktitle=iclr,
year={2025},
}

@inproceedings{lin-etal-2024-advancing,
  title={Advancing Large Language Models to Capture Varied Speaking Styles and Respond Properly in Spoken Conversations},
  author={Lin, Guan-Ting and Chiang, Cheng-Han and Lee, Hung-yi},
  booktitle=acl,
  pages={6626--6642},
  year={2024}
}

@inproceedings{pmlr-v202-biderman23a,
  title={Pythia: A Suite for Analyzing Large Language Models Across Training and Scaling},
  author={Biderman, Stella and Schoelkopf, Hailey and Anthony, Quentin Gregory and Bradley, Herbie and O'Brien, Kyle and Hallahan, Eric and Khan, Mohammad Aflah and Purohit, Shivanshu and Prashanth, Usvsn Sai and Raff, Edward and Skowron, Aviya and Sutawika, Lintang and Van Der Wal, Oskar},
  booktitle=icml,
  pages={2397--2430},
  year={2023},
  volume={202},
  series={Proceedings of Machine Learning Research},
}

@inproceedings{reimers2019sentence,
  title={Sentence-{BERT}: Sentence Embeddings using Siamese {BERT}-Networks},
  author={Reimers, Nils and Gurevych, Iryna},
  booktitle={Proc. EMNLP-IJCNLP},
  pages={3982--3992},
  year={2019}
}

@inproceedings{srivastav2025openasrleaderboardreproducible,
  title     = {{Open ASR Leaderboard: Towards Reproducible and Transparent Multilingual and Long-Form Speech Recognition Evaluation}},
  author    = {Vaibhav Srivastav and Steven Zheng and Eric Bezzam and Eustache Le Bihan and Nithin Rao Koluguri and Piotr Żelasko and Somshubra Majumdar and Adel Moumen and Sanchit Gandhi},
  year      = {2026},
  booktitle = interspeech,
  pages     = {6692--6697},
  issn      = {2958-1796},
}

@misc{qwen2025qwen25technicalreport,
      title={Qwen2.5 Technical Report}, 
      author={Qwen and An Yang and Baosong Yang and Beichen Zhang and Binyuan Hui and Bo Zheng and Bowen Yu and Chengyuan Li and Dayiheng Liu and Fei Huang and Haoran Wei and Huan Lin and Jian Yang and Jianhong Tu and Jianwei Zhang and Jianxin Yang and Jiaxi Yang and Jingren Zhou and Junyang Lin and Kai Dang and Keming Lu and Keqin Bao and Kexin Yang and Le Yu and Mei Li and Mingfeng Xue and Pei Zhang and Qin Zhu and Rui Men and Runji Lin and Tianhao Li and Tianyi Tang and Tingyu Xia and Xingzhang Ren and Xuancheng Ren and Yang Fan and Yang Su and Yichang Zhang and Yu Wan and Yuqiong Liu and Zeyu Cui and Zhenru Zhang and Zihan Qiu},
      year={2025},
      eprint={2412.15115},
      archivePrefix={arXiv},
      primaryClass={cs.CL},
}

@inproceedings{li2020universal,
  title={Universal phone recognition with a multilingual allophone system},
  author={Li, Xinjian and Dalmia, Siddharth and Li, Juncheng and Lee, Matthew and Littell, Patrick and Yao, Jiali and Anastasopoulos, Antonios and Mortensen, David R and Neubig, Graham and Black, Alan W and Florian, Metze},
  booktitle=icassp,
  pages={8249--8253},
  year={2020},
}
\bibliographystyle{icml2027}

\newpage
\appendix
\onecolumn

\section{Author Contributions}

\textbf{Adel Moumen} proposed the project, carried out all technical and modelling work, including implementation, data preparation, training, evaluations, baselines, ablations and the scaling-law analysis, and was the main writer of the paper and the figures. \textbf{Eeshan Gunesh Dhekane} and \textbf{Dan Busbridge} advised on the scaling-law methodology, and \textbf{Dan Busbridge} shared a reference code implementation for deriving scaling laws. \textbf{Tatiana Likhomanenko} contributed to initial project discussions, and to the preparation and curation of the training data used in this work. \textbf{Zakaria Aldeneh}, \textbf{Jie Chi}, and \textbf{Maureen de Seyssel} helped define the research direction and supervised the project throughout. All authors contributed feedback and revisions to the manuscript. 

\section{Model Architecture Details}
\label{app:architecture}

\begin{table}[ht!]
    \caption{Configurations and parameter counts for our scaled compute-optimal spoken LMs. Total counts include all $Q=8$ codebook embedding tables and untied output heads (with vocabulary padding).}
    \label{tab:architecture}
    \vspace{4pt}
    \centering
    \small
    \begin{tabular}{lrrrrr}
        \toprule
        Model & Layers ($L$) & Width ($d$) & Heads ($H$) & Backbone ($N$) & Total \\
        \midrule
        1B & 28 & 1792 & 14 & 1.079B & 1.139B \\
        3B & 40 & 2560 & 20 & 3.146B & 3.231B \\
        5B & 46 & 2944 & 23 & 4.784B & 4.882B \\
        7B & 52 & 3328 & 26 & 6.911B & 7.022B \\
        \bottomrule
    \end{tabular}
\end{table}

All spoken LMs are dense decoder-only transformers~\citep{vaswani2017attention} with causal multi-head self-attention, rotary position embeddings (base $10^5$), and pre-RMSNorm residual blocks. Feed-forward networks use a squared-ReLU activation with an expansion factor of $4$. Queries and keys are RMS-normalised per head and scaled by a fixed gain of $1.2$. All linear projections are bias-free, normalisation layers carry no learnable parameters, and dropout is disabled. Models are trained at a context length of $S = 2{,}048$ frame steps under $\mu$P width scaling~\citep{yang2021tuning} and CompleteP depth scaling ($\alpha = 1$)~\citep{dey2026don}.

Each of the $Q=8$ codebooks has its own input embedding table and untied linear output head, sharing a single transformer backbone. Following the delayed codebook pattern of \citet{copet2023simple} with offsets $(0, \dots, 7)$, embeddings from the $Q$ streams are summed at each frame step.

For a model of depth $L$, hidden width and head count are set to $d = 128\lceil L/2\rceil$ (simplifying to $d = 64L$ for even $L$) and $H = d/128$, keeping the per-head dimension fixed at $128$. The non-embedding backbone therefore contains exactly $N = 12Ld^2$ parameters ($4Ld^2$ in attention projections and $8Ld^2$ in feed-forward layers), which defines model capacity $N$ throughout our scaling analysis. Table~\ref{tab:architecture} lists backbone and total parameter counts for our compute-optimal $1$B--$7$B models. For zero-shot $\mu$P and CompleteP hyperparameter transfer (Section~\ref{sec:models_and_training}), we sweep a $4$-layer ($40$M-parameter) base proxy trained for $10$k steps (${\sim}5$B tokens) over base learning rate $\eta_0 \in \{1, 3, 4, 10, 30, 100\}\times 10^{-4}$ (extended up to $1.0$ around the optimum), weight decay $\lambda_0 \in \{0.001, 0.003, 0.006, 0.007, 0.01, 0.03, 0.07, 0.1, 0.2\}$, and $\beta_2 \in \{0.9, 0.95, 0.99\}$, selecting $(\eta_0 = 0.5, \lambda_0 = 6\times 10^{-3}, \beta_2 = 0.95)$.

\section{First-Codebook Loss-Weight Ablation}
\label{app:weights}

\begin{table}[ht!]
  \centering
  \small
  \definecolor{cwGain}{HTML}{228833}
  \definecolor{cwLoss}{HTML}{BB3333}
  \definecolor{cwZero}{HTML}{737373}
  \providecommand{\cwdelta}[2]{\makebox[2.6em][r]{\textsuperscript{\textcolor{#1}{\ensuremath{#2}}}}}
  \setlength{\tabcolsep}{4pt}
  \renewcommand{\arraystretch}{1.08}
  \caption{First-codebook loss-weight ($w_1$) ablation across contrastive likelihood benchmarks, holding residual weights at $w_{2,\dots,8}=1$. Accuracies (\%) are averaged equally across models of depth $L \in \{14, 18, 22\}$ trained at $C \in \{9\times 10^{18}, 3\times 10^{19}, 9\times 10^{19}\}$~FLOPs. Group means weight constituent tasks equally, and the overall mean weights the three groups equally. Bold marks the row maximum; superscripts denote percentage-point differences relative to uniform weighting ($w_1=1$; \textcolor{cwGain}{gains} and \textcolor{cwLoss}{drops}).}
  \label{tab:coarse_weight_all_metrics}
  \vspace{4pt}
  \begin{tabular}{@{}lrrrrrr@{}}
    \toprule
    Task & $w_1=1$ & $w_1=5$ & $w_1=10$ & $w_1=25$ & $w_1=50$ & $w_1=100$ \\
    \midrule
    \multicolumn{7}{@{}l}{\textit{Linguistic}} \\
    \texttt{sSC} (StoryCloze) & 51.79 & 53.39\cwdelta{cwGain}{+1.60} & 53.41\cwdelta{cwGain}{+1.62} & \textbf{54.09}\cwdelta{cwGain}{+2.30} & 53.18\cwdelta{cwGain}{+1.39} & 53.82\cwdelta{cwGain}{+2.03} \\
    \texttt{sTC} (TopicCloze) & 59.54 & 66.88\cwdelta{cwGain}{+7.34} & 66.72\cwdelta{cwGain}{+7.18} & 67.77\cwdelta{cwGain}{+8.23} & \textbf{68.06}\cwdelta{cwGain}{+8.52} & 65.25\cwdelta{cwGain}{+5.71} \\
    \texttt{sWUGGY} & 55.70 & 64.41\cwdelta{cwGain}{+8.70} & 65.66\cwdelta{cwGain}{+9.96} & 66.06\cwdelta{cwGain}{+10.36} & \textbf{66.43}\cwdelta{cwGain}{+10.72} & 66.18\cwdelta{cwGain}{+10.48} \\
    \texttt{sBLiMP} & 51.41 & 55.71\cwdelta{cwGain}{+4.30} & 57.33\cwdelta{cwGain}{+5.92} & 58.51\cwdelta{cwGain}{+7.10} & \textbf{59.33}\cwdelta{cwGain}{+7.92} & 58.91\cwdelta{cwGain}{+7.50} \\
    \addlinespace[2pt]
    \emph{Linguistic average} & 54.61 & 60.10\cwdelta{cwGain}{+5.49} & 60.78\cwdelta{cwGain}{+6.17} & 61.61\cwdelta{cwGain}{+7.00} & \textbf{61.75}\cwdelta{cwGain}{+7.14} & 61.04\cwdelta{cwGain}{+6.43} \\
    \midrule
    \multicolumn{7}{@{}l}{\textit{SALMon Consistency}} \\
    Speaker consistency & 76.55 & 78.56\cwdelta{cwGain}{+2.01} & \textbf{80.07}\cwdelta{cwGain}{+3.52} & 77.39\cwdelta{cwGain}{+0.84} & 78.06\cwdelta{cwGain}{+1.51} & 78.06\cwdelta{cwGain}{+1.51} \\
    Gender consistency & 80.57 & 80.74\cwdelta{cwGain}{+0.17} & \textbf{81.07}\cwdelta{cwGain}{+0.50} & 80.57\cwdelta{cwZero}{0.00} & 80.74\cwdelta{cwGain}{+0.17} & 80.15\cwdelta{cwLoss}{-0.42} \\
    Sentiment consistency & \textbf{74.20} & 71.36\cwdelta{cwLoss}{-2.85} & 69.01\cwdelta{cwLoss}{-5.19} & 65.33\cwdelta{cwLoss}{-8.88} & 63.15\cwdelta{cwLoss}{-11.06} & 62.98\cwdelta{cwLoss}{-11.22} \\
    Room (\texttt{RIR}) consistency & \textbf{85.09} & 77.22\cwdelta{cwLoss}{-7.87} & 75.04\cwdelta{cwLoss}{-10.05} & 74.20\cwdelta{cwLoss}{-10.89} & 72.36\cwdelta{cwLoss}{-12.73} & 71.86\cwdelta{cwLoss}{-13.23} \\
    Background (all) consistency & \textbf{74.04} & 70.18\cwdelta{cwLoss}{-3.85} & 68.84\cwdelta{cwLoss}{-5.19} & 65.33\cwdelta{cwLoss}{-8.71} & 63.32\cwdelta{cwLoss}{-10.72} & 63.57\cwdelta{cwLoss}{-10.47} \\
    Background (domain) consistency & \textbf{76.72} & 72.70\cwdelta{cwLoss}{-4.02} & 71.52\cwdelta{cwLoss}{-5.19} & 68.17\cwdelta{cwLoss}{-8.54} & 64.82\cwdelta{cwLoss}{-11.89} & 66.58\cwdelta{cwLoss}{-10.13} \\
    \addlinespace[2pt]
    \emph{Consistency average} & \textbf{77.86} & 75.13\cwdelta{cwLoss}{-2.74} & 74.26\cwdelta{cwLoss}{-3.60} & 71.83\cwdelta{cwLoss}{-6.03} & 70.41\cwdelta{cwLoss}{-7.45} & 70.53\cwdelta{cwLoss}{-7.33} \\
    \midrule
    \multicolumn{7}{@{}l}{\textit{SALMon Semantic--Acoustic Alignment}} \\
    Sentiment alignment & 47.24 & 46.90\cwdelta{cwLoss}{-0.34} & 47.40\cwdelta{cwGain}{+0.17} & 48.24\cwdelta{cwGain}{+1.01} & \textbf{48.74}\cwdelta{cwGain}{+1.51} & \textbf{48.74}\cwdelta{cwGain}{+1.51} \\
    Background alignment & 49.08 & 53.43\cwdelta{cwGain}{+4.36} & 54.27\cwdelta{cwGain}{+5.19} & \textbf{54.44}\cwdelta{cwGain}{+5.36} & \textbf{54.44}\cwdelta{cwGain}{+5.36} & 54.27\cwdelta{cwGain}{+5.19} \\
    \addlinespace[2pt]
    \emph{Alignment average} & 48.16 & 50.17\cwdelta{cwGain}{+2.01} & 50.84\cwdelta{cwGain}{+2.68} & 51.34\cwdelta{cwGain}{+3.18} & \textbf{51.59}\cwdelta{cwGain}{+3.43} & 51.51\cwdelta{cwGain}{+3.35} \\
    \midrule
    \textbf{Overall average} & 60.21 & 61.80\cwdelta{cwGain}{+1.59} & \textbf{61.96}\cwdelta{cwGain}{+1.75} & 61.59\cwdelta{cwGain}{+1.38} & 61.25\cwdelta{cwGain}{+1.04} & 61.03\cwdelta{cwGain}{+0.82} \\
    \bottomrule
  \end{tabular}
\end{table}

\paragraph{Setup.}
Using the training recipe of Section~\ref{sec:models_and_training}, we sweep the first-codebook weight $w_1 \in \{1, 5, 10, 25, 50, 100\}$ in Equation~\ref{eq:lm_loss} while holding residual weights fixed at $w_{2,\dots,8} = 1$. For each value of $w_1$, we train models of depth $L \in \{14, 18, 22\}$ at compute budgets $C \in \{9\times 10^{18}, 3\times 10^{19}, 9\times 10^{19}\}$~FLOPs, respectively, and average benchmark accuracies across the three scales. Tasks are grouped into linguistic benchmarks, SALMon consistency, and SALMon semantic--acoustic alignment, with equal weight assigned to each group in the overall average.

\paragraph{Results.}
Table~\ref{tab:coarse_weight_all_metrics} shows a clear trade-off between linguistic discrimination and fine acoustic consistency. Upweighting the first codebook to $w_1 = 10$ improves linguistic accuracy by $+6.17$~pp and semantic--acoustic alignment by $+2.68$~pp over uniform weighting ($w_1 = 1$), at the cost of a $3.60$~pp drop in consistency (concentrated in room, background, and sentiment consistency, whereas speaker and gender consistency peak at $w_1 = 10$). Pushing $w_1 \ge 25$ yields diminishing linguistic returns ($\le 0.97$~pp beyond $w_1 = 10$) while degrading consistency by a further $2.4\text{--}3.9$~pp. We therefore adopt $w_1 = 10$ throughout the main paper, as it achieves the highest overall score ($61.96\%$). 





\section{FLOPs Calculation.}
\label{app:flops_calculation}
We estimate model-training FLOPs from the leading-order
matrix-multiplication cost of the forward and backward passes.
Let $L$ denote the number of transformer layers, $h$ the hidden
dimension, $T$ the context length, and $D$ the total number of
transformer sequence positions processed during training.

Our transformers use standard multi-head attention and a
two-layer feed-forward network with intermediate dimension
$4h$. The transformer backbone therefore contains
\begin{equation}
    N = 12Lh^2
\end{equation}
parameters, excluding input embeddings and output heads.
Let $N_{\mathrm{out}}$ denote the total number of output-head
parameters: $N_{\mathrm{out}} = QK_{\mathrm{pad}}h$ for the
$Q$ speech codebooks and $N_{\mathrm{out}} = V_{\mathrm{pad}}h$
for text, where the vocabulary dimensions include padding.

We estimate training FLOPs per sequence position as
\begin{equation}
    f = 6(N + N_{\mathrm{out}}) + 6LhT,
    \qquad C = Df,
    \label{eq:training_compute}
\end{equation}
using $T=2048$. The factor $6$ accounts for the forward
matrix multiplications (two FLOPs per weight and position)
and their backward passes (approximately four).
The additional $6LhT$ term accounts for attention-score
and value-aggregation matrix multiplications, approximating
the causal attention pattern as $T^2/2$ query--key pairs
per sequence.

\section{Evaluation Details}
\label{app:evaluations}

Evaluations are organised across the four categories introduced in Section~\ref{sec:intro}: linguistic, paralinguistic, indexical, and acoustic. Contrastive likelihood benchmarks rank candidates by length-normalised log-likelihood under the evaluated spoken LM using the training codebook weights ($w_1 = 10, w_{2,\dots,8} = 1$) unless noted otherwise. We report accuracy (\%, $\uparrow$), with chance at $50\%$ for paired comparisons and $1/m$ for $m$-way multiple choice.

Continuation metrics score generated audio strictly after the prompt. Waveforms are reconstructed with the frozen Mimi waveform decoder~\citep{defossez2024moshi}, and text-based continuation metrics operate on transcripts produced by Whisper \texttt{large-v3-turbo}~\citep{radford2023robust} as it achieves good ASR performance~\citep{srivastav2025openasrleaderboardreproducible}. Ground-truth reference continuations are passed through the identical tokeniser--decoder and transcription pipeline.

\paragraph{Linguistic.}
\begin{itemize}
    \item \textbf{\texttt{sWUGGY} and \texttt{sBLiMP}~\citep{nguyen2020zero}.} For \texttt{sWUGGY} (lexical discrimination between a real spoken word and a phonotactically matched non-word), we reuse the original published ZeroSpeech benchmark audio directly. For \texttt{sBLiMP} (syntactic acceptability across grammatical vs.\ ungrammatical minimal pairs), we replace the legacy ZeroSpeech TTS audio by resynthesising all pairs from text-corrected prompts using the Kokoro \texttt{af\_heart} voice to avoid synthesis artefacts that confound acoustic-sensitive unified tokens, and re-evaluate all baselines in Table~\ref{tab:models} on these identical stimuli.
    \item \textbf{Spoken StoryCloze (\texttt{sSC}) and Spoken TopicCloze (\texttt{sTC})~\citep{hassid2023textually}.} Reusing the four-sentence story prompts and candidate fifth-sentence endings from \citet{hassid2023textually} (\texttt{sSC} contrasts the true ending against an adversarial causal/temporal distractor; \texttt{sTC} draws the distractor from an unrelated story), we resynthesise all prompts and endings using the Kokoro \texttt{af\_heart} voice and evaluate all Table~\ref{tab:models} models on the same resynthesised audio.
    \item \textbf{Spoken \texttt{ARC-Easy} and \texttt{HellaSwag}.} Adapting the written multiple-choice \texttt{ARC-Easy} (elementary factual and scientific reasoning) and \texttt{HellaSwag} (four-way commonsense event completion) benchmarks to speech, we synthesise all prompts and candidate options from text using the Kokoro \texttt{af\_heart} voice and select the candidate with the highest length-normalised conditional log-likelihood.
    \item \textbf{Multi-speaker variants.} Retaining the exact text prompts and candidate options of \texttt{sSC}, \texttt{sTC}, and \texttt{ARC-Easy}, we newly synthesise \texttt{MS-sSC}, \texttt{MS-sTC}, and \texttt{MS-ARC-Easy} across four Qwen3-TTS voices~\citep{hu2026qwen3} to assess robustness to variations in speaker voice and speech synthesis.
    \item \textbf{Generative perplexity (\texttt{GenPPL}, $\downarrow$)~\citep{lakhotia2021generative}.} Following the ASR-and-LM continuation protocol of \citet{lakhotia2021generative}, we update both pretrained components by transcribing continuations with Whisper \texttt{large-v3-turbo}~\citep{radford2023robust} and scoring each continuation transcript $y_i$ conditioned on its prompt transcript $p_i$ under frozen Qwen2.5-1.5B~\citep{qwen2025qwen25technicalreport}:
    \begin{equation}
        \mathrm{PPL}_i = \exp\!\left(-\frac{1}{|y_i|} \log p_{\mathrm{Qwen}}(y_i \mid p_i)\right).
    \end{equation}
    We report the arithmetic mean. Because degenerate repetition can artificially depress perplexity, \texttt{GenPPL} should be interpreted jointly with topical and phonotactic metrics.
    \item \textbf{Sentence-BERT similarity (\texttt{SBERT}, $\uparrow$)~\citep{reimers2019sentence}.} Following transcript-similarity continuation evaluations~\citep{park2024long}, we reuse the pretrained \texttt{all-MiniLM-L6-v2}\footnote{\url{https://huggingface.co/sentence-transformers/all-MiniLM-L6-v2}} encoder unchanged and compute mean cosine similarity between Whisper transcripts of the generated and ground-truth continuations.
    \item \textbf{Phoneme Jensen--Shannon divergence (\texttt{pJSD}, $\downarrow$)~\citep{ramapuram2026scaling}.} Adopting the corpus-level phone $n$-gram divergence formulation of \citet{ramapuram2026scaling} unchanged, we reuse the pretrained Allosaurus phone recogniser~\citep{li2020universal} to transcribe generated and reference continuations into phone sequences and compute base-$2$ Jensen--Shannon divergence in $[0, 1]$ for $n \in \{1, 3, 5, 10\}$.
\end{itemize}

\paragraph{Paralinguistic.}
\begin{itemize}
    \item \textbf{ProsAudit~\citep{de2023prosaudit}.} We reuse the original published English ProsAudit recordings without modification across both minimal-pair splits (\emph{Protosyntax}, contrasting natural prosodic phrase boundaries against unnatural syntactic breaks, and \emph{Lexical}, contrasting inter-word against intra-word inserted pauses), adapting only the scoring rule to our multi-codebook weighted log-likelihood (Equation~\ref{eq:lm_loss}).
    \item \textbf{SALMon sentiment consistency and alignment~\citep{maimon2025salmon}.} We reuse the original published SALMon audio stimuli directly without resynthesis for both sentiment consistency (stable affective delivery vs.\ a mid-utterance shift in vocal emotion) and sentiment--content alignment (vocal emotion matching vs.\ contradicting lexical sentiment).
\end{itemize}

\paragraph{Indexical.}
\begin{itemize}
    \item \textbf{SALMon speaker and gender consistency~\citep{maimon2025salmon}.} We reuse the original published SALMon audio stimuli unchanged, testing preference for a single consistent speaker over a mid-utterance speaker switch within or across annotated gender.
    \item \textbf{WavLM speaker similarity ($\uparrow$)~\citep{chen2022wavlm,borsos2023audiolm}.} Following the prompt--continuation speaker-consistency protocol of \citet{borsos2023audiolm}, we reuse the pretrained \texttt{wavlm-base-plus-sv}\footnote{\url{https://huggingface.co/microsoft/wavlm-base-plus-sv}} speaker-verification model off-the-shelf and compute mean cosine similarity between embeddings of the $3$-second prompt and up to $5$~seconds of voiced continuation.
\end{itemize}

\paragraph{Acoustic.}
\begin{itemize}
    \item \textbf{SALMon acoustic consistency and background alignment~\citep{maimon2025salmon}.} We reuse the original published SALMon audio stimuli unchanged across room (\texttt{RIR}) consistency (fixed impulse response vs.\ mid-utterance switch), background consistency across arbitrary classes (\emph{all}) or within-class recordings (\emph{domain}), and background--content alignment (environmental sound matching vs.\ mismatching spoken meaning).
    \item \textbf{Fr\'echet Audio Distance (\texttt{FAD}, $\downarrow$)~\citep{kilgour2018fr}.} Following \citet{kilgour2018fr} without modification, we reuse the pretrained AudioSet VGGish encoder to compute corpus-level Fr\'echet distance between Gaussian fits to $128$-dimensional embeddings of generated and reference continuations.
    \item \textbf{\texttt{DNSMOS} P.808 ($\uparrow$)~\citep{reddy2021dnsmos} and \texttt{NISQA} ($\uparrow$)~\citep{mittag2021nisqa}.} We reuse the released pretrained checkpoints unchanged (\texttt{DNSMOS} P.808 \texttt{model\_v8.onnx} and \texttt{NISQA} v2 \texttt{nisqa.tar}, capturing noise, colouration, discontinuities, and loudness) to report utterance-mean reference-free predicted MOS on generated continuations.
    \item \textbf{Meta AudioBox Aesthetics~\citep{tjandra2025meta}.} We reuse the released pretrained AudioBox predictors unchanged to score voiced continuations on a $1\text{--}10$ scale across \emph{Production Quality} (PQ, $\uparrow$; technical clarity), \emph{Content Enjoyment} (CE, $\uparrow$; listening appeal), \emph{Content Usefulness} (CU, $\uparrow$; creative utility), and \emph{Production Complexity} (PC; scene complexity, descriptive rather than directional). Alongside the four individual scores (Appendix~\ref{app:validation_loss_others}), we report the directional aggregate $(\mathrm{PQ} + \mathrm{CE} + \mathrm{CU})/3$ in Figure~\ref{fig:benchmark-scaling}b.
\end{itemize}

\section{Neural Scaling Laws}
\label{app:neural_scaling_laws}

\begin{table}[ht!]
  \caption{Fitted scaling-law coefficients for LibriHeavy
  \texttt{test-clean-large} across first-codebook weights ($w_1$, holding
  $w_{2,\dots,8}=1$). Both laws take the form
  $L(N,D)=(A/N^\alpha+B/D^\beta)^k+E$:
  Skaling fits $k$, while additive Chinchilla fixes $k=1$.
  $E$ denotes irreducible loss, and $(A,\alpha)$ and $(B,\beta)$
  parameterise model-capacity and data scaling, respectively.
  $R^2$ is evaluated on fitted allocation means in log validation-loss space.
  MRE denotes mean relative error on fitted
  ($\le 1.8\times10^{20}$~FLOPs) and held-out
  ($3\times10^{20}$~FLOPs) allocation means.}
  \label{tab:scaling_fit_app}
  \vspace{4pt}
  \centering
  \small
  \begin{tabular}{l cccccc ccc}
    \toprule
    & \multicolumn{6}{c}{Coefficients}
    & \multicolumn{3}{c}{Fit quality} \\
    \cmidrule(lr){2-7} \cmidrule(lr){8-10}
    Weighting & $E$ & $A$ & $\alpha$ & $B$ & $\beta$ & $k$
    & $R^2$ & MRE$_{\text{train}}$ & MRE$_{\text{test}}$ \\
    \midrule
    \multicolumn{10}{l}{\textbf{Skaling} \cite{videau2026skaling}} \\
    \addlinespace[2pt]
    $w_1 = 10$ (CW10)
    & $2.312$ & $915.31$ & $0.3507$ & $3.156\times10^{7}$
    & $0.7923$ & $0.3176$ & $0.9972$ & $0.163\%$ & $0.307\%$ \\
    \midrule
    \multicolumn{10}{l}{\textbf{Chinchilla} \cite{hoffmann2022training}} \\
    \addlinespace[2pt]
    $w_1 = 10$ (CW10)
    & $2.8604$ & $22.51$ & $0.2077$ & $3.306\times10^{4}$
    & $0.5325$ & $1$ & $0.9872$ & $0.349\%$ & $0.529\%$ \\
    \bottomrule
  \end{tabular}
\end{table}

\paragraph{Fitting procedure and extrapolation validation.}
Following \citet{hoffmann2022training} and \citet{videau2026skaling}, we estimate $(\log A, \log B, \log E, \alpha, \beta, k)$ in Equation~\ref{eq:skaling} on seed-mean validation losses from the seven smaller IsoFLOP budgets ($C \le 1.8\times 10^{20}$~FLOPs) by minimising the Huber loss ($\delta = 10^{-3}$) of the log-residuals, $\log \hat{L}(N, D) - \log L(N, D)$, using L-BFGS-B across a multi-start initialisation grid. Predictive accuracy is evaluated via mean relative error, $\mathrm{MRE} = \frac{1}{M}\sum_{i=1}^{M} |\hat{L}_i - L_i| / L_i$.

\begin{figure}[ht!]
  \centering
  \includegraphics[width=\textwidth]{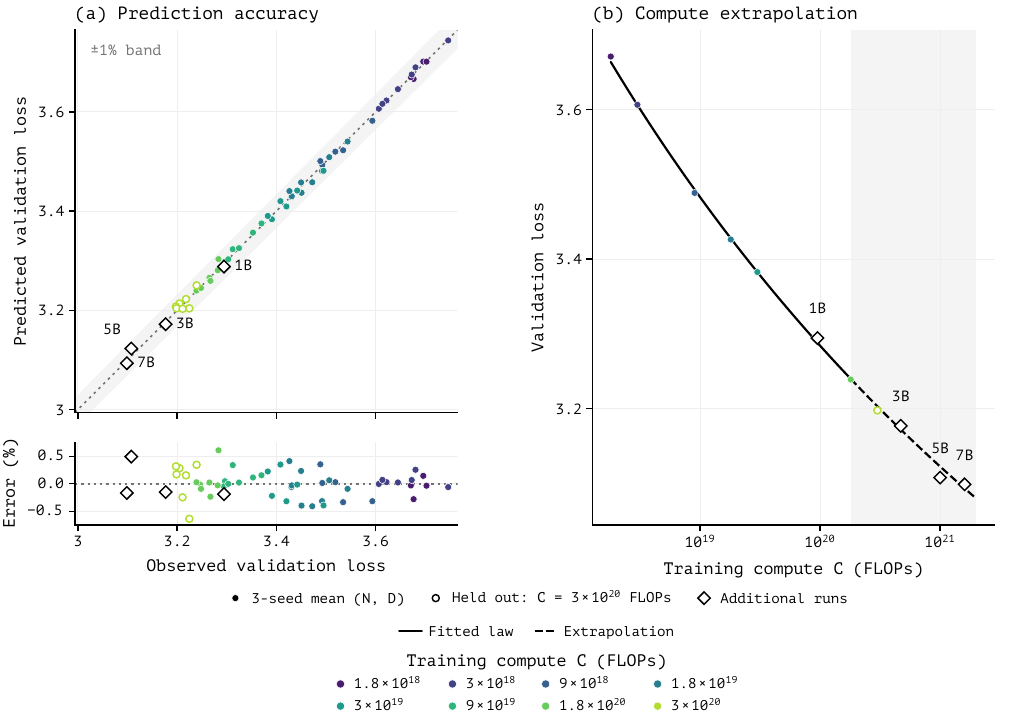}
  \caption{Predictive accuracy and out-of-sample extrapolation of Equation~\ref{eq:skaling} ($w_1 = 10$). (a)~Predicted versus observed validation loss and relative error (\%) across fitted budgets ($C \le 1.8\times 10^{20}$~FLOPs; filled circles), held-out configurations ($C = 3\times 10^{20}$~FLOPs; open circles), and compute-optimal $1$B--$7$B runs (diamonds). (b)~Compute-optimal loss frontier $L^*(C)$ and extrapolation to $1$B--$7$B spoken LMs up to ${\sim}1.5\times 10^{21}$~FLOPs.}
  \label{fig:scaling_extrapolation_summary}
\end{figure}

Figure~\ref{fig:scaling_extrapolation_summary}a plots predicted against achieved validation loss across all $(N, D)$ configurations: fitted runs ($\mathrm{MRE}_{\text{train}} = 0.163\%$), held-out $3\times 10^{20}$~FLOPs runs ($\mathrm{MRE}_{\text{test}} = 0.307\%$), and scaled $1$B--$7$B runs all lie well within the $\pm 1\%$ error band, substantially outperforming the $0.49\%$ train and $0.80\%$ test MRE reported for continuous diffusion spoken LMs~\citep{ramapuram2026scaling}. Figure~\ref{fig:scaling_extrapolation_summary}b confirms that our compute-optimal $1$B--$7$B spoken LMs closely track the extrapolated frontier $L^*(C)$ up to ${\sim}1.5\times 10^{21}$~FLOPs ($\mathrm{MRE} = 0.251\%$). 

\paragraph{Standard additive scaling law.}
We fit the standard additive (Chinchilla) form
\begin{equation}
  \widehat{L}(N,D) = E + \frac{A}{N^{\alpha}} + \frac{B}{D^{\beta}},
  \label{eq:chinchilla_appendix}
\end{equation}
where $N$ is the absolute number of non-embedding transformer backbone parameters and $D$ is the absolute training-token count. The target is LibriHeavy \texttt{test-clean-large} validation loss with $w_1 = 10$ weighting. We average three seeds at each $(N,D)$ allocation, fit the $45$ allocations with $C < 3\times 10^{20}$~FLOPs, and hold out the seven allocations at $C = 3\times 10^{20}$~FLOPs. The fitting objective is the summed Huber loss on log validation loss ($\delta = 10^{-3}$), selecting the best converged solution from $720$ L-BFGS-B initialisations. The outer exponent is fixed at $k=1$ in this additive form.


\section{Scaled-Up Metrics}
\label{app:scaled_up_metrics}

\begin{figure}[t]
    \centering
    \includegraphics[width=\textwidth,height=0.78\textheight,keepaspectratio]{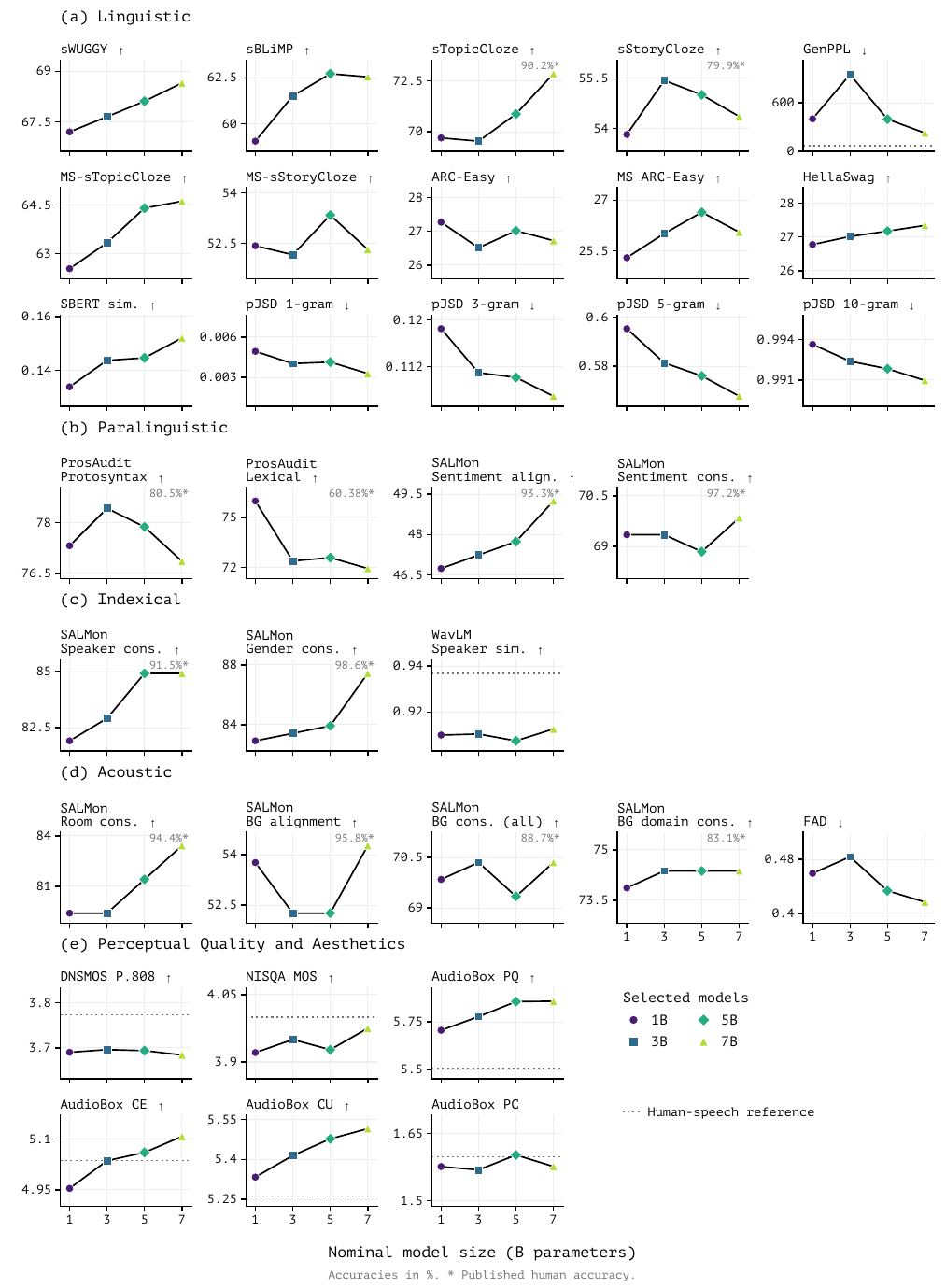}
    \caption{Evaluation metrics across the $1$B, $3$B, $5$B, and $7$B compute-optimal spoken LMs.
    Models match Table~\ref{tab:models}; all metrics for each model come from
    the same final checkpoint and evaluation pass.
    Points are individual runs; lines connect observations, and arrows indicate the preferred direction.
    Dotted lines show recorded-speech references; starred annotations give published
    human accuracy on the original benchmark stimuli.
    ProsAudit shows lexical and protosyntax accuracy separately.
    Generation metrics use LibriHeavy \texttt{test-clean-large} with $3$-second prompts,
    first/residual codebook temperatures of $0.8/0.6$, and nucleus sampling with $p=0.95$.}
    \label{fig:scaleup_downstream}
\end{figure}

Figure~\ref{fig:scaleup_downstream} presents the full evaluation of our $1$B, $3$B, $5$B, and $7$B spoken LMs trained using the compute-optimal allocations derived in Section~\ref{sec:scaling_laws}. These results complement Table~\ref{tab:models} with individual linguistic, paralinguistic, indexical, and acoustic metrics, including both contrastive likelihood tasks and open-ended continuations. All metrics for each model are obtained from the same final checkpoint using the evaluation protocol described in Appendix~\ref{app:evaluations}.

The $7$B model achieves $62.5\%$ on \texttt{sBLiMP}, $68.7\%$ on \texttt{sWUGGY}, $54.4\%$ on \texttt{sSC}, $72.8\%$ on \texttt{sTC}, and $71.7\%$ on aggregate SALMon, improving over the $1$B model on all five benchmarks. Individual tasks nevertheless exhibit different scaling trends. Among the four scaled models, lexical acceptability, topical coherence, and aggregate SALMon attain their highest scores at $7$B, while syntactic acceptability peaks at $5$B ($62.7\%$) and story commonsense reasoning at $3$B ($55.4\%$). These results show broad improvements with scale alongside task-specific plateaus and fluctuations. The continuation metrics provide a complementary view of semantic coherence, speaker preservation, acoustic continuity, and perceptual quality.

\section{Text Language Model Scaling Setup}
\label{app:text_scaling_setup}

\begin{table}[ht!]
    \caption{Configurations, token budgets, and training compute for our six corpus-matched text LMs.}
    \label{tab:text_lm_configs}
    \vspace{4pt}
    \centering
    \small
    \begin{tabular}{rrrrrrr}
        \toprule
        Layers ($L$) & Width ($d$) & Heads ($H$) & Backbone ($N$) & Tokens ($D$) & Updates & Compute ($C$) \\
        \midrule
        12 & 768 & 6 & 84.93M & 1.29B & 2,451 & $1.7\times 10^{18}$ \\
        16 & 1024 & 8 & 201.33M & 3.05B & 5,810 & $7.1\times 10^{18}$ \\
        20 & 1280 & 10 & 393.22M & 5.95B & 11,348 & $2.3\times 10^{19}$ \\
        24 & 1536 & 12 & 679.48M & 10.28B & 19,608 & $6.1\times 10^{19}$ \\
        28 & 1792 & 14 & 1.079B & 16.33B & 31,138 & $1.4\times 10^{20}$ \\
        32 & 2048 & 16 & 1.611B & 24.37B & 46,480 & $3.0\times 10^{20}$ \\
        \bottomrule
    \end{tabular}
\end{table}

To control for training-corpus composition when comparing modalities in Section~\ref{sec:text_vs_speech}, we train a six-model scaling series of text LMs from scratch on the transcripts of the $7$M-hour English conversational corpus used to pre-train our spoken LMs (Section~\ref{sec:data}), validating on a held-out in-domain transcript split.

\paragraph{Data, tokenisation, and architecture.}
Transcripts are tokenised with the Qwen2.5 subword tokeniser \cite{qwen2025qwen25technicalreport} and sampled as random $2{,}048$-token windows. Text LMs share the exact dense decoder-only transformer backbone of our spoken LMs (Appendix~\ref{app:architecture}), replacing the $Q=8$ delayed audio streams with a single subword input embedding matrix and untied language-modelling readout head.

\paragraph{Training.}
Rather than sweeping $(N, D)$ allocations per budget to fit a separate text IsoFLOP frontier, we train six models ($L \in \{12, 16, 20, 24, 28, 32\}$, $N$ from $84.93$M to $1.611$B) assuming Chinchilla-style token-to-parameter ratio $D/N \approx 15.13$~\citep{hoffmann2022training} (Table~\ref{tab:text_lm_configs}). Each model is trained at a global batch size of $524{,}288$ tokens ($256$ sequences of $2{,}048$ tokens) using AdamW ($\beta_1 = 0.9, \beta_2 = 0.95$, base $\epsilon = 10^{-8}$, gradient clipping at $1.0$) with $1{,}000$ linear warmup updates followed by cosine decay to zero, under FP32 computation with FP8 linear weights. Hyperparameters follow $\mu$P width scaling~\citep{yang2021tuning} and CompleteP depth scaling ($\alpha = 1.0$)~\citep{dey2026don}, with base learning rate $\eta_0 = 0.01$, and base weight decay $\lambda_0 = 0.2$. Text-model training compute follows Appendix~\ref{app:flops_calculation}, using the corresponding text output-projection parameter count.

\paragraph{Evaluation.}
Final checkpoints are evaluated via length-normalised log-likelihood on the written text counterparts of our spoken linguistic benchmarks (Appendix~\ref{app:evaluations}): \texttt{sBLiMP} ($1{,}000$ subject--verb agreement minimal pairs), StoryCloze (\texttt{sSC}), TopicCloze (\texttt{sTC}), and four-way multiple-choice \texttt{ARC-Easy}.

\section{Spoken and Text Linguistic Scaling Exponents}
\label{app:text_vs_speech_exponents}

Table~\ref{tab:gamma} reports the fitted power-law exponents ($M \propto C^{\gamma}$) and log-space $R^2$ values across compute for our corpus-matched conversational text LMs and compute-optimal spoken LMs (Figure~\ref{fig:text_vs_speech}), alongside the Pile-trained Pythia text LMs and mixed-corpus HuBERT spoken LMs reported by \citet{cuervo2024scaling}.

\begin{table}[ht!]
  \caption{Power-law exponents of linguistic benchmark accuracy with compute, $M \propto C^{\gamma}$, across our corpus-matched text LMs, compute-optimal unified spoken LMs, and prior benchmarks~\citep{cuervo2024scaling}.}
  \label{tab:gamma}
  \vspace{4pt}
  \centering
  \small
  \begin{tabular}{llcccccccc}
    \toprule
    & & \multicolumn{2}{c}{\texttt{sBLiMP}} & \multicolumn{2}{c}{\texttt{sTC}} & \multicolumn{2}{c}{\texttt{sSC}} & \multicolumn{2}{c}{\texttt{ARC-Easy}} \\
    \cmidrule(lr){3-4} \cmidrule(lr){5-6} \cmidrule(lr){7-8} \cmidrule(lr){9-10}
    Model & Training data & $\gamma$ & $R^2$ & $\gamma$ & $R^2$ & $\gamma$ & $R^2$ & $\gamma$ & $R^2$ \\
    \midrule
    \multicolumn{10}{l}{\emph{Text LMs}} \\
    Pythia~\citep{cuervo2024scaling} & The Pile & 0.066 & 0.97 & 0.039 & 0.96 & 0.046 & 0.98 & --- & --- \\
    Ours & Conversational & 0.011 & 0.69 & 0.023 & 0.91 & 0.039 & 0.99 & 0.059 & 0.96 \\
    \midrule
    \multicolumn{10}{l}{\emph{Spoken LMs}} \\
    HuBERT units~\citep{cuervo2024scaling} & Mix + TTS & 0.021 & 0.99 & 0.025 & 0.99 & 0.017 & 0.97 & --- & --- \\
    Unified tokens (ours) & Conversational & 0.020 & 0.98 & 0.012 & 0.78 & 0.002 & 0.11 & $-0.008$ & 0.75 \\
    \bottomrule
  \end{tabular}
\end{table}

\section{Validation Loss Across Evaluation Splits}
\label{app:validation_loss_others}

\begin{figure}[ht!]
  \centering
  \includegraphics[width=\textwidth]{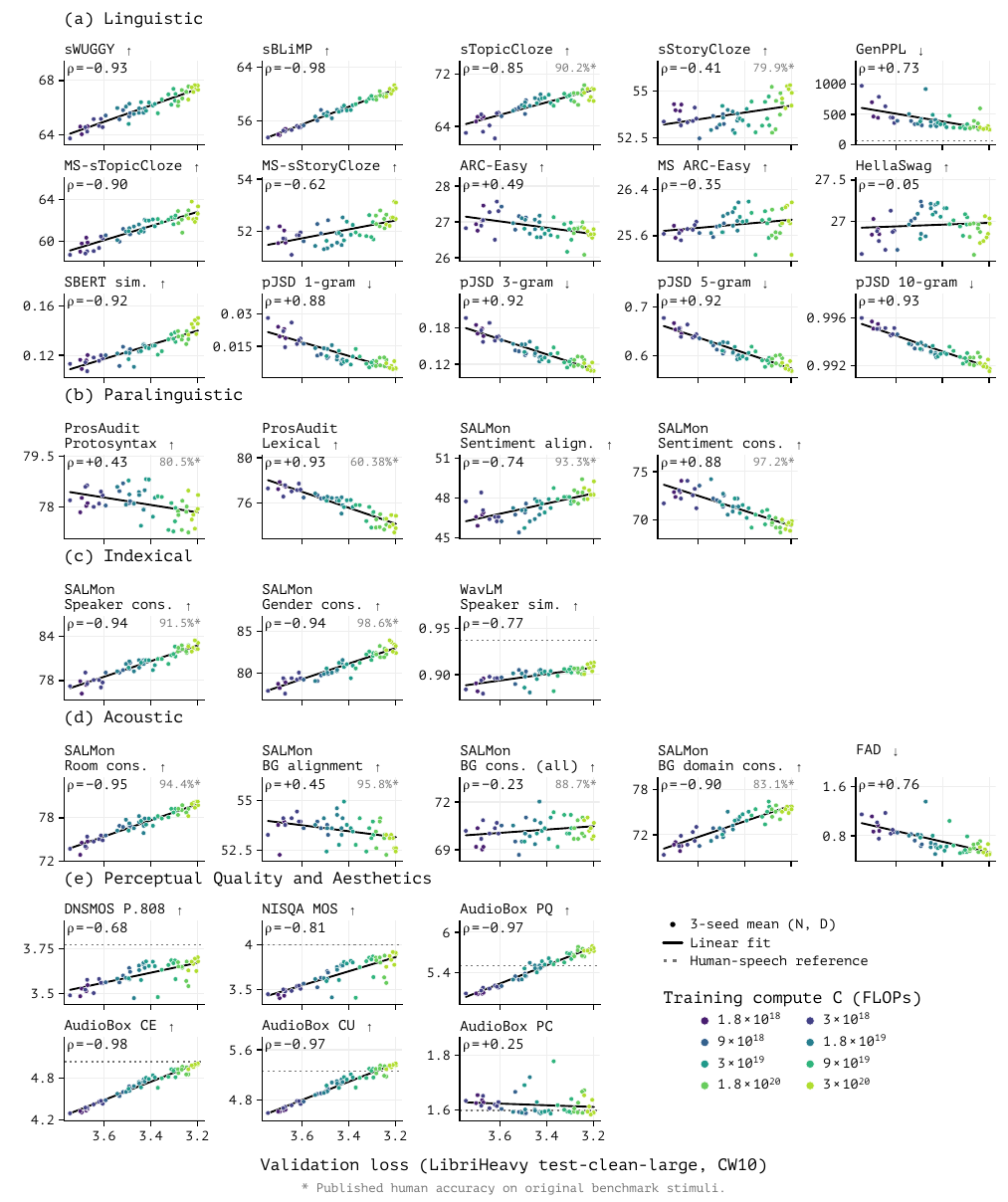}
  \caption{All $33$ evaluation metrics versus LibriHeavy \texttt{test-clean-large} validation loss across the IsoFLOP grid ($w_1 = 10, w_{2,\dots,8} = 1$). Each point averages three seeds at one $(N, D)$ configuration, coloured by compute $C$ ($52$ configurations per panel; $50$ for \texttt{GenPPL} after excluding seed-means $> 1{,}000$). Solid lines denote linear fits with $R^2$ reported on displayed means; dotted lines mark ground-truth continuation baselines and starred values mark published human benchmark accuracies.}
  \label{fig:all_metrics_clean_cw10}
\end{figure}

\begin{figure}[ht!]
  \centering
  \includegraphics[width=\textwidth]{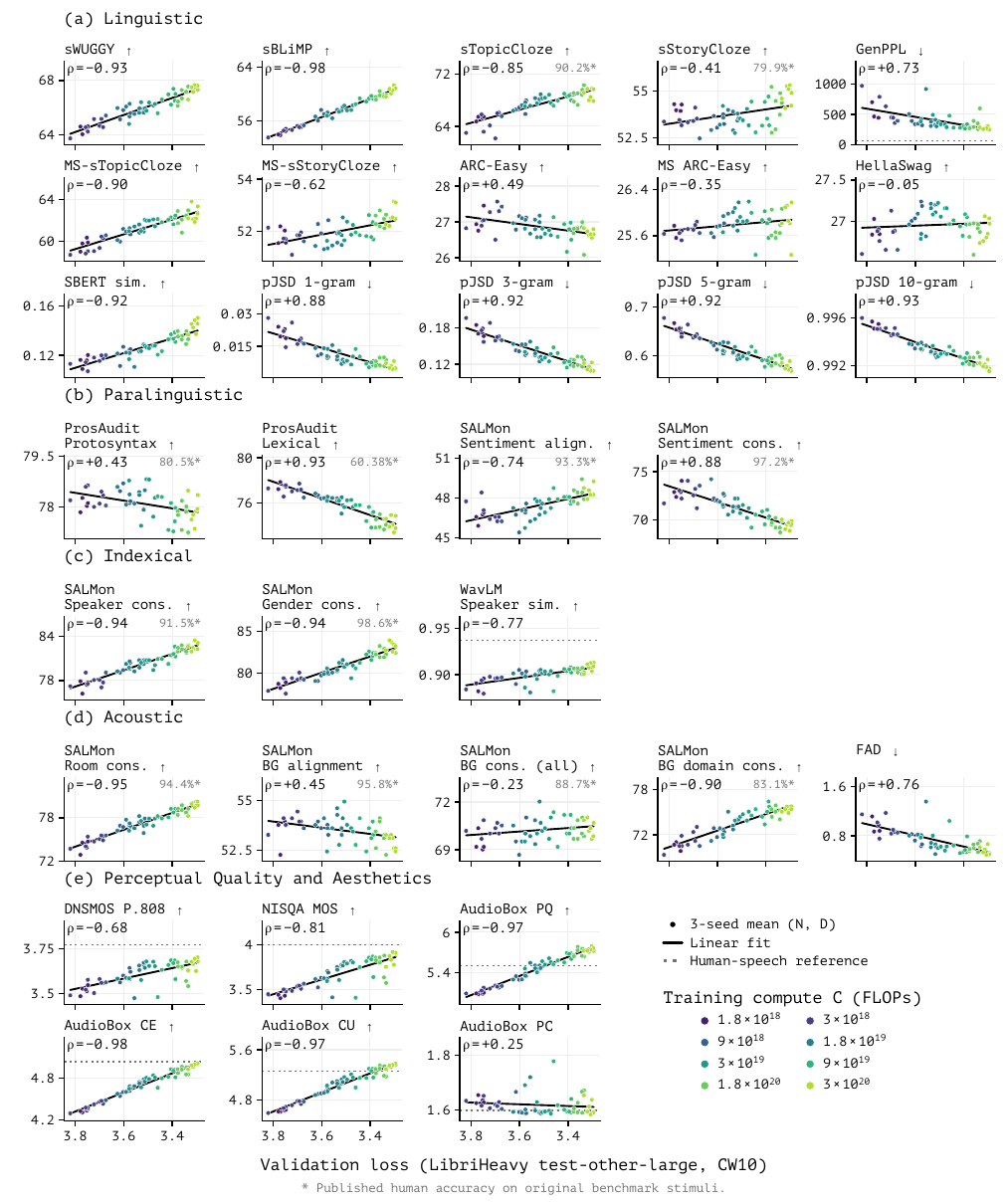}
  \caption{All $33$ evaluation metrics versus LibriHeavy \texttt{test-other-large} validation loss across the IsoFLOP grid ($w_1 = 10, w_{2,\dots,8} = 1$; generative metrics evaluated on LibriHeavy \texttt{test-clean-large} prompts). Plotting conventions match Figure~\ref{fig:all_metrics_clean_cw10}.}
  \label{fig:all_metrics_other_cw10}
\end{figure}

\begin{figure}[ht!]
  \centering
  \includegraphics[width=\textwidth]{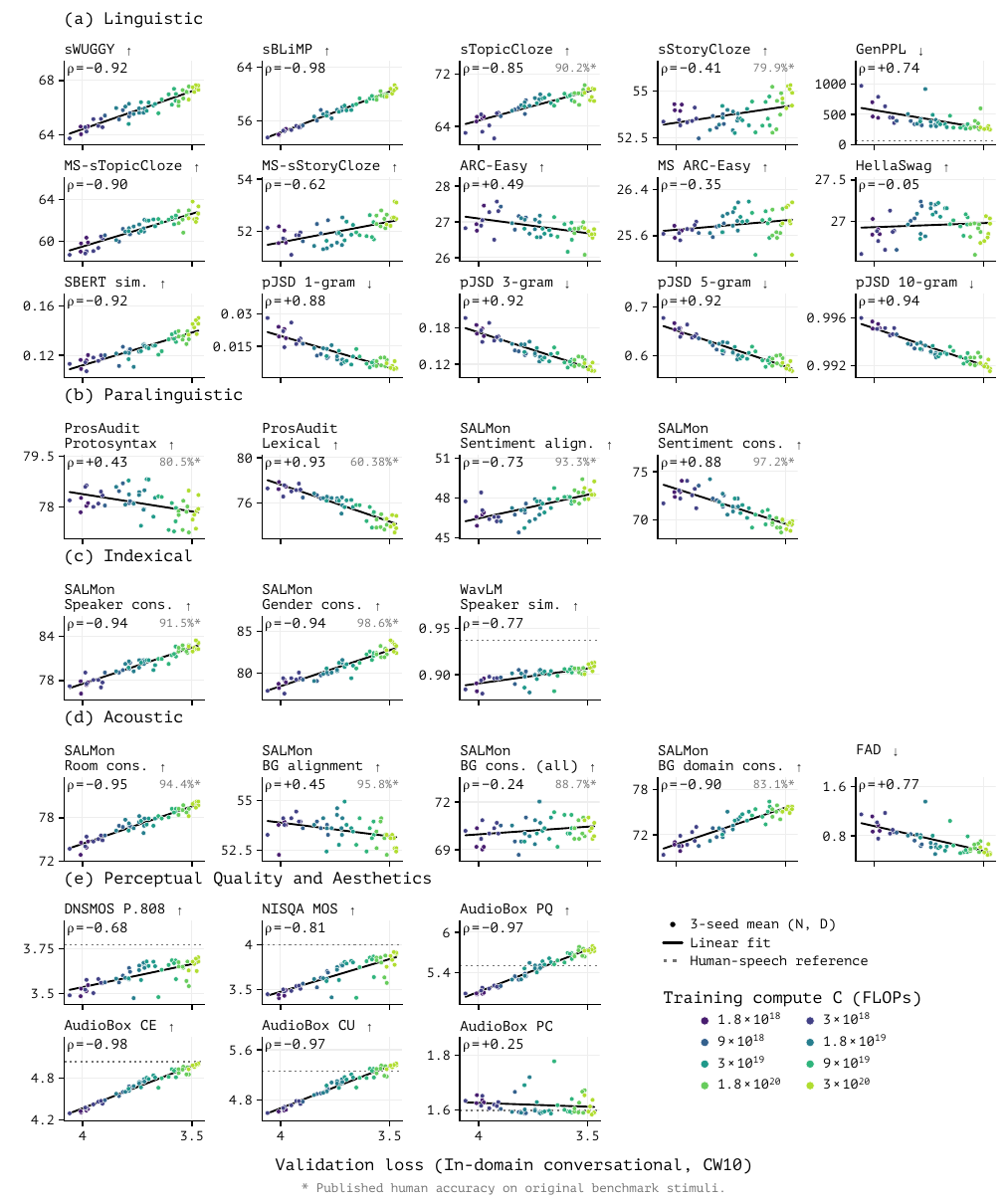}
  \caption{All $33$ evaluation metrics versus held-out in-domain conversational validation loss across the IsoFLOP grid ($w_1 = 10, w_{2,\dots,8} = 1$; generative metrics evaluated on LibriHeavy \texttt{test-clean-large} prompts). Plotting conventions match Figure~\ref{fig:all_metrics_clean_cw10}.}
  \label{fig:all_metrics_indomain_cw10}
\end{figure}

Figures~\ref{fig:all_metrics_clean_cw10}, \ref{fig:all_metrics_other_cw10}, and~\ref{fig:all_metrics_indomain_cw10} plot all $33$ evaluation metrics against validation loss evaluated on LibriHeavy \texttt{test-clean-large}, LibriHeavy \texttt{test-other-large}, and a held-out in-domain conversational split, respectively, confirming that the correlations and scaling trends in Section~\ref{sec:loss_vs_speech} are robust to validation domain.

\section{Evaluations with Uniform Codebook Weights}
\label{app:evals_same_weight_coarse_acoustic}

\begin{figure}[ht!]
  \centering
  \includegraphics[width=\textwidth]{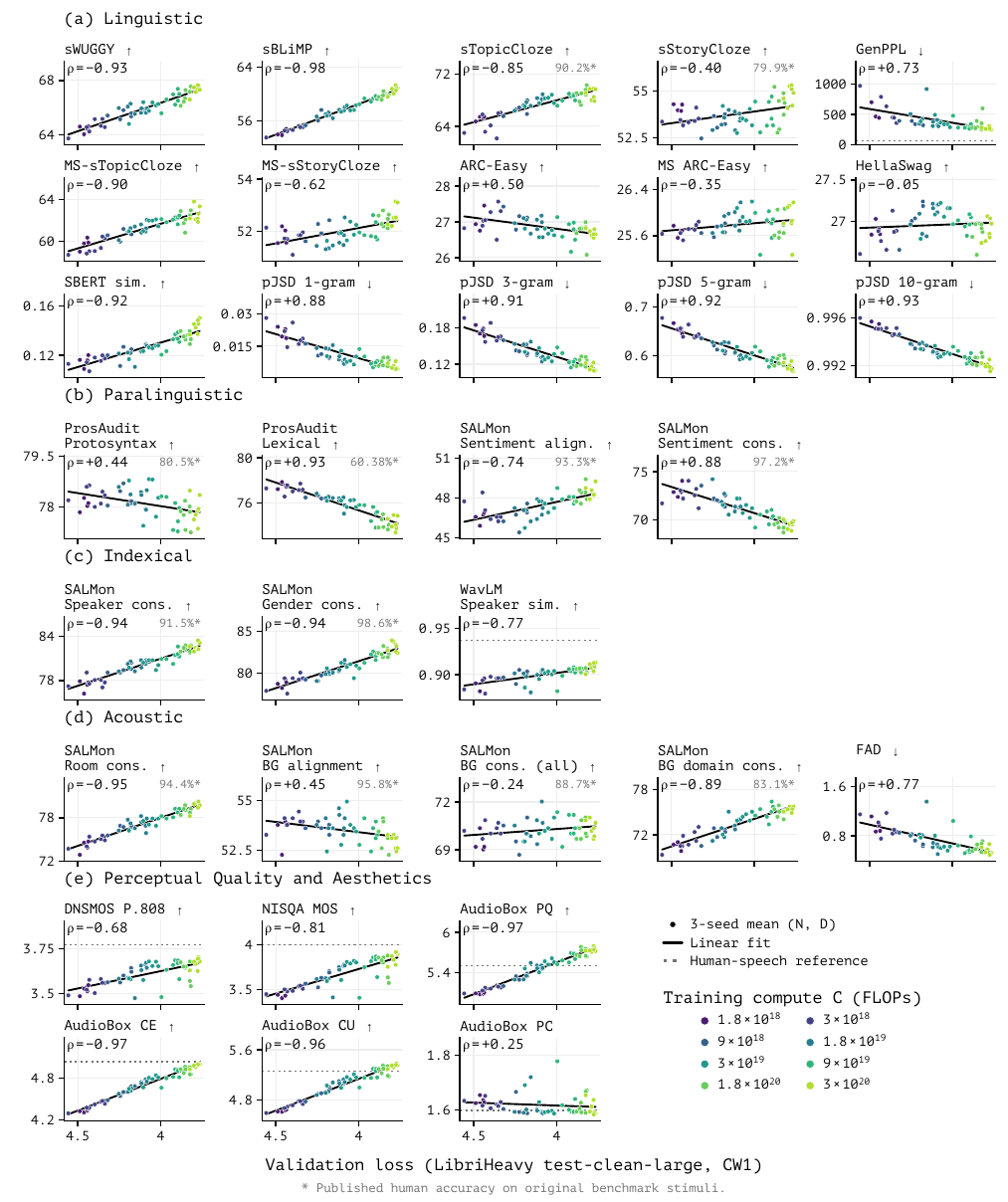}
  \caption{All $33$ evaluation metrics versus uniformly weighted ($w_q = 1$) validation loss on LibriHeavy \texttt{test-clean-large} across the IsoFLOP grid. Plotting conventions match Figure~\ref{fig:all_metrics_clean_cw10}.}
  \label{fig:all_metrics_clean_cw1}
\end{figure}

\begin{figure}[ht!]
  \centering
  \includegraphics[width=\textwidth]{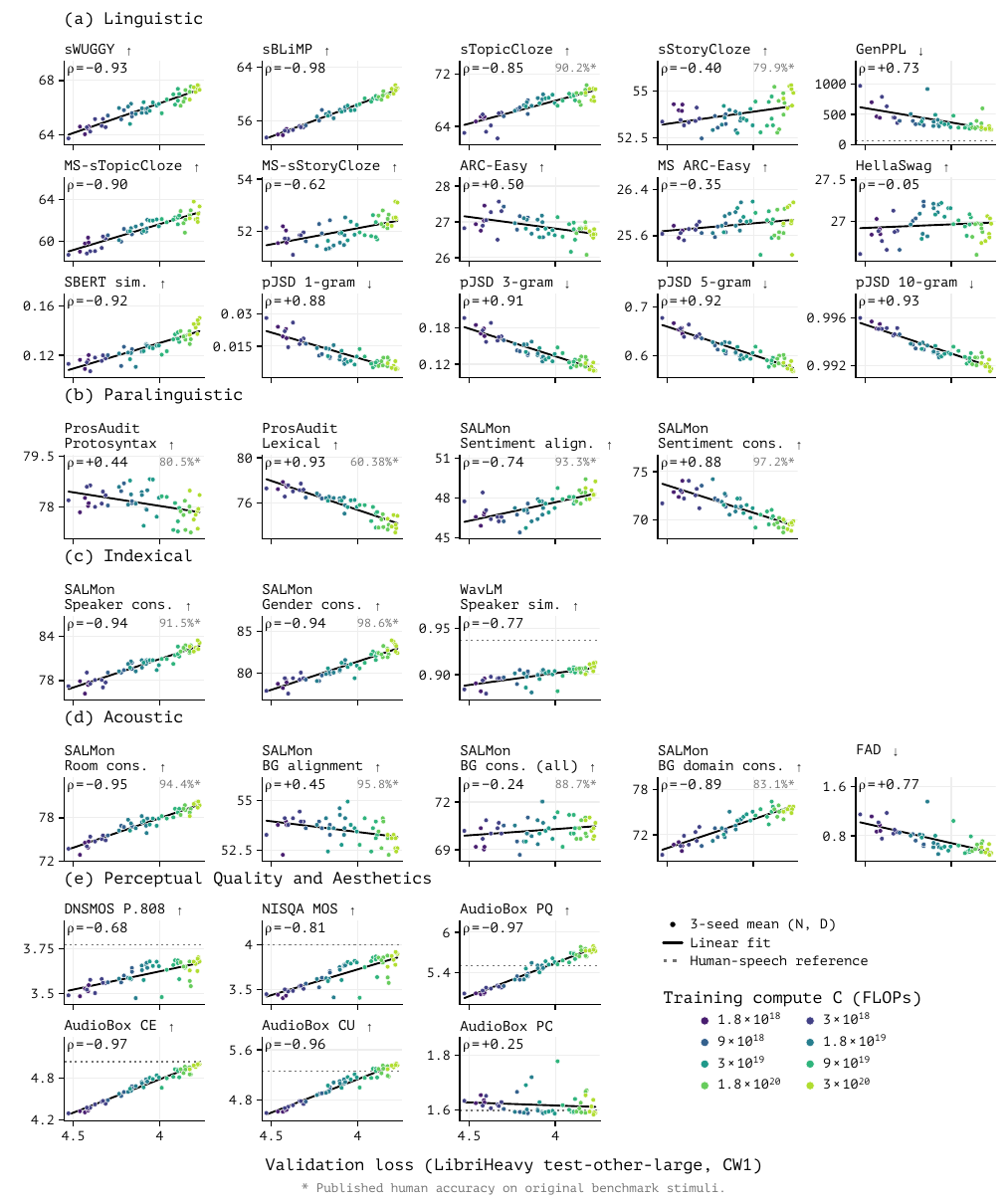}
  \caption{All $33$ evaluation metrics versus uniformly weighted ($w_q = 1$) validation loss on LibriHeavy \texttt{test-other-large} across the IsoFLOP grid. Plotting conventions match Figure~\ref{fig:all_metrics_clean_cw10}.}
  \label{fig:all_metrics_other_cw1}
\end{figure}

Figures~\ref{fig:all_metrics_clean_cw1} and~\ref{fig:all_metrics_other_cw1} repeat the full metric correlation analysis when validation loss is computed with uniform weights across all $Q = 8$ codebooks ($w_q = 1$).

\section{Evaluations with First Codebook Only}
\label{app:evals_coarse_codebook_only}

\begin{figure}[ht!]
  \centering
  \includegraphics[width=\textwidth]{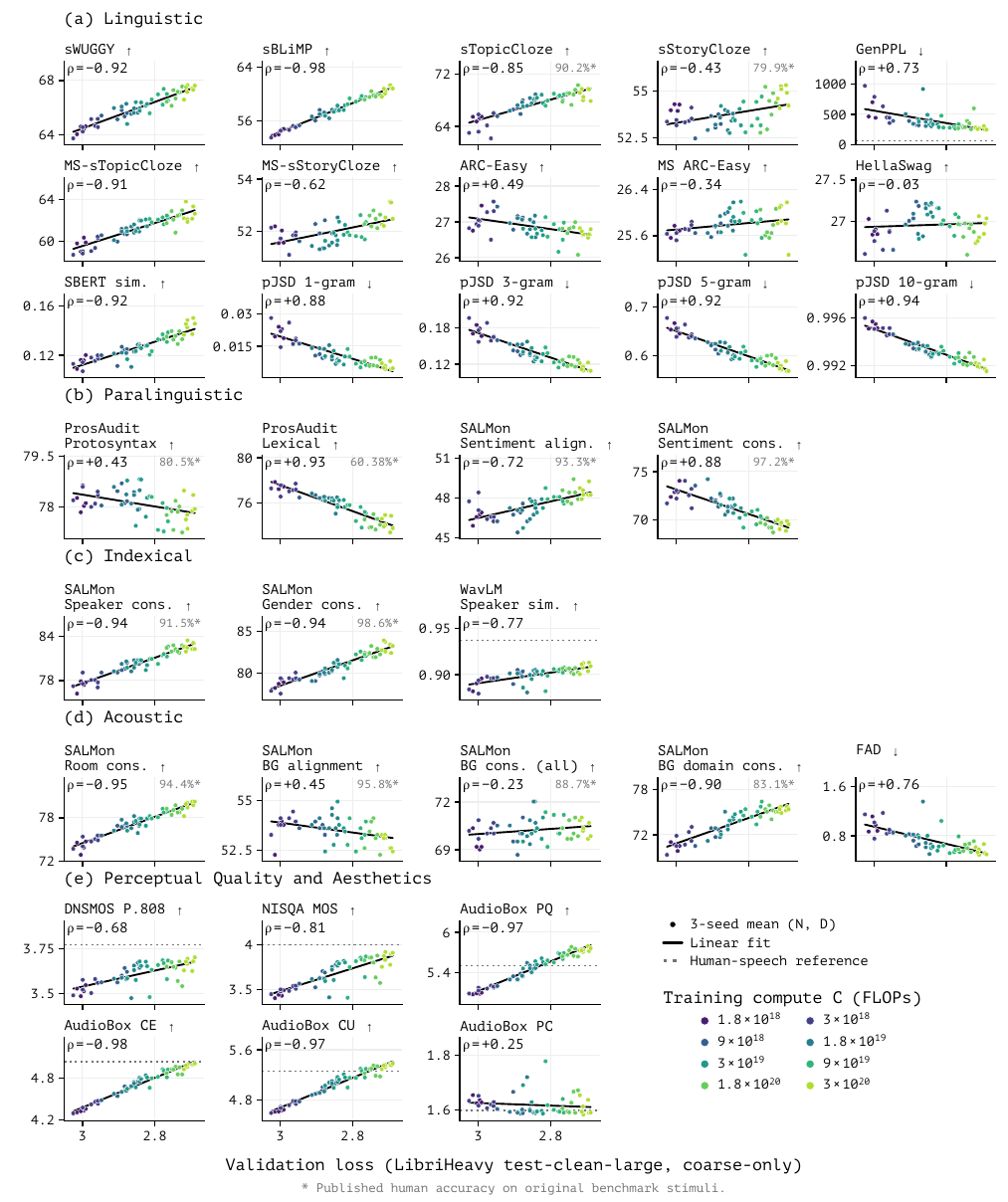}
  \caption{All $33$ evaluation metrics versus first-codebook ($q = 1$) validation loss on LibriHeavy \texttt{test-clean-large} across the IsoFLOP grid. Plotting conventions match Figure~\ref{fig:all_metrics_clean_cw10}.}
  \label{fig:all_metrics_clean_coarse_only}
\end{figure}

\begin{figure}[ht!]
  \centering
  \includegraphics[width=\textwidth]{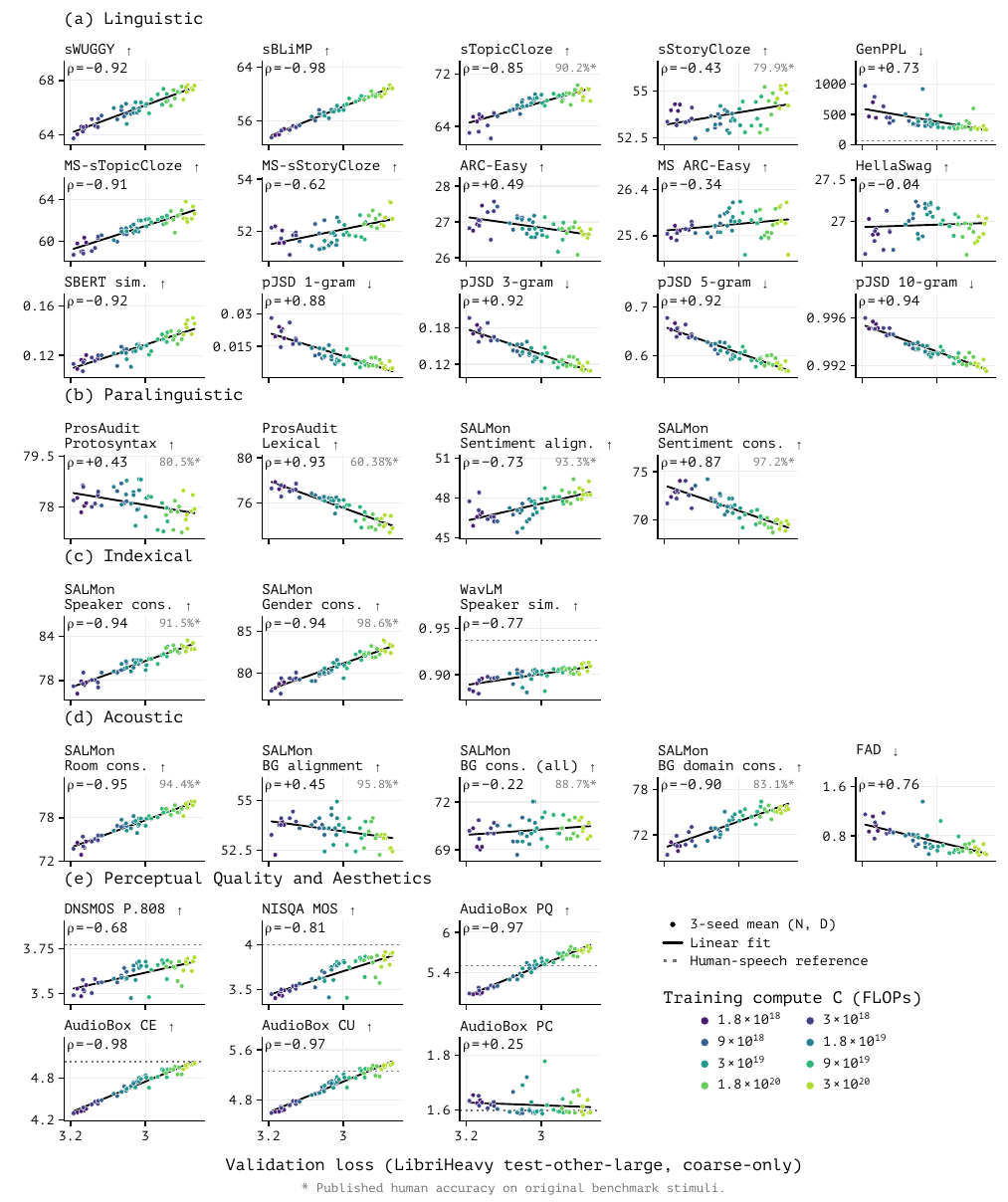}
  \caption{All $33$ evaluation metrics versus first-codebook ($q = 1$) validation loss on LibriHeavy \texttt{test-other-large} across the IsoFLOP grid. Plotting conventions match Figure~\ref{fig:all_metrics_clean_cw10}.}
  \label{fig:all_metrics_other_coarse_only}
\end{figure}

Figures~\ref{fig:all_metrics_clean_coarse_only} and~\ref{fig:all_metrics_other_coarse_only} evaluate metric correlations against validation loss measured solely on the first Mimi codebook ($q = 1$), keeping model conditioning and benchmark scoring unchanged.

\end{document}